\documentclass[preprint,review,12pt]{elsarticle}
\usepackage[a4paper, total={6.5in, 8in}]{geometry}
\usepackage[utf8]{inputenc}
\usepackage[T1]{fontenc}
\usepackage{graphicx}
\usepackage{subcaption}
\usepackage{amsmath,amssymb}
\usepackage[ruled,vlined,linesnumbered]{algorithm2e}
\usepackage{multirow}
\usepackage{booktabs}
\usepackage{float}
\usepackage[version=4]{mhchem}
\usepackage{siunitx}
\usepackage{longtable,tabularx}
\usepackage{textcomp}
\usepackage{url}
\makeatletter
\def\ps@pprintTitle{%
  \let\@oddhead\@empty
  \let\@evenhead\@empty
  \def\@oddfoot{\hbox to \textwidth{\footnotesize\itshape Preprint\hfill\@date}}%
  \let\@evenfoot\@oddfoot}
\makeatother
\date{October 23, 2026}

\begin{document}

\begin{frontmatter}

\title{Event-Based Optimal Planning and Scheduling for Satellite Maintenance Under Stochastic Service Demand}

\author[inst1]{Susmitha Patnala}
\author[inst2]{Vincent Mousseau}
\author[inst1]{Adam Abdin\corref{cor1}}

\ead{adam.abdin@centralesupelec.fr}

\cortext[cor1]{Corresponding author}

\address[inst1]{Laboratoire de G\'enie Industriel, CentraleSup\'elec, Universit\'e Paris-Saclay, France}

\address[inst2]{Math\'ematiques et Informatique pour la Complexit\'e et les Syst\`emes, CentraleSup\'elec, Universit\'e Paris-Saclay, France}

\begin{abstract}
This study develops an event-based modeling and optimization framework for on-orbit servicing under stochastic maintenance demands. The multi-satellite maintenance servicing problem is formulated as a semi-Markov decision process (SMDP) to capture the sequential nature of decision-making in optimal maintenance planning for a satellite constellation.
Decision epochs are separated by action-dependent durations representing orbital transfers, preventive and corrective maintenance, and waiting. Satellite health evolves according to a continuous-time Markov chain over each event duration, allowing multiple degradation transitions between consecutive decision epochs. The framework incorporates duration-dependent discounting, within-event cost accrual, continuous propellant accounting, and discrete fuel-time transfer modes to balance propellant usage, mission time, and service needs. The resulting high-dimensional problem is solved using approximate dynamic programming (ADP) with post-decision states, a hierarchically aggregated value-function approximation, and complete-episode backward returns.

Case studies of medium Earth orbit and geostationary Earth orbit evaluate limited- and unlimited-fuel operations, sensitivity to degradation rates, and the operational value of multiple transfer modes. At the reference degradation rate of $0.002\,\mathrm{day}^{-1}$, the limited-fuel MEO case achieves a longer mean operational lifetime and shorter service delay than the GEO case. Preventive maintenance combined with the efficient-propellant transfer mode dominates the action distribution, while faster modes are chosen only selectively.
Relative to an ADP baseline restricted to the low-$\Delta v$ mode, the three-mode policy shortens the mean service delay in both orbital regimes. On a three-satellite benchmark solved exactly by dynamic programming, the trained ADP policy matches the optimal value to within 0.0142\%. Additional experiments show that this approach provides a tractable approximate solution for the tested constellation sizes up to 15 satellites.

\end{abstract}


\end{frontmatter}

\section{Nomenclature}
{\renewcommand\arraystretch{1.05}
\subsection*{Symbols}
\noindent\begin{longtable}{@{}l @{\quad=\quad} l@{}}
$a_e$                          & action selected at event $e$ \\
$\mathcal{A}_e$                  & set of all actions\\
$c_{\text{travel}}$                        & travel cost coefficient per unit $\Delta v$ \\
 $c_{\text{penalty}}$                       & penalty rate for exceeding allowable service window at satellite $j$ \\
$c_{\text{d}}$                        & depreciation cost of servicing vehicle per unit time\\
$c_{\text{down}}$              & downtime cost rate per unit time per failed satellite \\
$c_{\rm PM},\,c_{\rm CM}$      & fixed costs for preventive and corrective maintenance actions, respectively \\
$\gamma$                        & discount factor per day \\
$\beta$ & continuous discount rate, $\beta=-\ln(\gamma)$  \\
$\varepsilon$                   & exploration probability \\
$e$                            & event index ($e=0,1,2,\dots$) \\
$f_e$                          & remaining propellant mass (kg) at the end of event $e$ \\
$g_0$                          & standard acceleration due to gravity at sea level \\
$g$ & value-function aggregation level, $g\in\{0,\ldots,7\}$ \\
$h_e^i$                        & health of satellite $i$ at event $e$ \\
$H_e$                          & health-state vector at event $e$ \\
$I_{sp}$                       & specific impulse (s) of the propellant\\
$\kappa_{\text{PM}}$           & relative weight on PM-stage (warning) delay penalties \\
$k_e^{(g)}$ & aggregation-table key at level $g$ \\
$\lambda$            & weights for fuel and time trade-off  \\
$\ell_e$                       & location of the servicing vehicle at event $e$ \\
$m$                            & number of satellites in the constellation considered \\
$m_0$                          & initial mass (dry + remaining propellant) \\
$m_p$                          & propellant mass (kg) used for a particular travel action\\
$\mathcal{M}$                  & set of satellites, $\{1,2,\dots,m\}$ \\
$N_{g,k}$ & number of observations in hierarchy cell $(g,k)$ \\
$\theta_{pq}$ &  degradation rate constant from health state $p$ to $q$, where $p<q$\\
$\Delta\theta$                 & phase separation between servicing vehicle and target \\
$\Delta t_e$                   & duration of event $e$ (days) \\
$\Delta v_{i\to j}$            & velocity change for orbital transfer from satellite $i$ to $j$ \\
$\mu$                           & gravitational parameter of Earth \\
$\Delta v_1,\Delta v_2$        & departure and arrival impulses for a Lambert transfer \\
$\mathcal{T}(s'|s,a)$          & state transition probability\\
$r_{\text{PM}}, r_{\text{CM}}$                       & servicing benefit for restoring a satellite to as-good-as-new health state\\
& using preventive and corrective maintenance, respectively \\
$r_p$                          & perigee radius of transfer orbit \\
$r_{\text{safe}}$              & minimum allowable perigee radius (safety constraint) \\
$R_e(s_e,a_e)$                 & immediate reward for action $a_e$ at state $s_e$ \\
$s_e$                          & pre-decision system state at event $e$ \\
$s_e^x$                        & post-decision system state at event $e$ \\
$s_{g,k}^2$ & sample variance in hierarchy cell $(g,k)$ \\
$\hat t_e^i$                   & actual continuous time satellite $i$ has spent in its current health state at event $e$ \\
$T_e$                          & absolute simulation time at event $e$ \\
$T_w$                          & allowable service window (days) \\
$\tau$                         & total transfer window (Lambert optimization variable) \\
$\tau_{\text{transfer}}$       & time of flight for the impulsive transfer \\
$\tau_{\text{wait}}$           & coasting (waiting) duration before initiating transfer \\
$\mathrm{Travel}(i, j, \delta_e)$ & travel action from satellite $i$ to $j$ with fuel level $\delta_e\in\{\mathrm{low,med,high}\}$ \\
$V(s_e)$                       & pre-decision value function \\
$V^x(s_e^x)$                   & post-decision value function \\
$\bar V_{g,k}^{x}$ & sample-mean post-decision value in cell $(g,k)$ \\
$\omega_e$             & exogenous information (stochastic demand) arriving between events $e-1$ and $e$ \\
$w_{e,g}$ & WIMSE weight assigned to aggregation level $g$ \\

\end{longtable}

\subsection*{Subscripts and superscripts}
\noindent\begin{longtable}{@{}l @{\quad=\quad} l@{}}
$(\cdot)^i$                     & quantity for satellite $i$ \\
$(\cdot)^j$                     & quantity for target satellite $j$ \\
$(\cdot)^x$                     & post–decision value/state (after action, before new info) \\
$(\cdot)_e$                     & quantity evaluated at event $e$ \\
\end{longtable}

\subsection*{Acronyms}
\noindent\begin{longtable}{@{}l @{\quad=\quad} l@{}}
ADP   & approximate dynamic programming \\
DP    & dynamic programming \\
MDP   & Markov decision process \\
OOS   & on-orbit servicing \\
PM    & preventive maintenance \\
CM    & corrective maintenance \\
CBM   & condition-based maintenance \\
CTMC & continuous-time Markov chain \\
SMDP  & semi-Markov decision process \\
RH    & rolling horizon \\
RL    & reinforcement learning \\
TSP   & traveling salesman problem \\
VRP   & vehicle routing problem \\
FLP   & facility location problem \\
MILP  & mixed-integer linear programming \\
LEO   & low Earth orbit \\
MEO   & medium Earth orbit \\
GEO   & geostationary Earth orbit \\
SSO   & Sun-synchronous orbit \\
RAAN  & right ascension of the ascending node \\
TLE   & two-line element \\
TOF   & time of flight \\
WIMSE & weighted inverse estimated mean-squared-error aggregation \\
\end{longtable}
}

\section{Introduction}
Current satellite operations practices are becoming increasingly unsustainable, contributing to the growing presence of orbital debris and long-term risks to the space environment. When a satellite reaches the end of its life, it is typically replaced with a new one, a practice that is resource-intensive and contributes to orbital congestion \cite{esa2025spaceenvironment}. Extending satellite lifetimes through on-orbit servicing (OOS) offers a promising alternative. OOS refers to on-orbit activities conducted by a servicing spacecraft that inspects, repairs, refuels, or otherwise assists another resident space object, thereby reducing debris generation, promoting reusability, and enhancing the long-term viability of the space industry \cite{froehlich2020orbit,BARNHART202083}.

Effective mission planning and scheduling are vital to the operational success and technical and economic viability of OOS missions. Planning involves determining the optimal sequence of satellites to be serviced within a specified mission time, subject to operational constraints. Scheduling focuses on optimizing the timing of that sequence by determining the durations of rendezvous, servicing, and transfer segments, all while incorporating orbital dynamics. Together, these two elements form the foundation of optimal OOS mission design. The interlinked challenges of planning and scheduling OOS missions have motivated research into adapted models that can handle the combinatorial and time-dependent aspects.

The earliest planning and scheduling study by \citet{shen2002optimal} focused on the optimal scheduling problem for circular constellations. Subsequent studies adapted techniques from Earth-based logistics and operations research (OR) problems, such as the traveling salesman problem (TSP) \cite{bourjolly2006orbit}, vehicle routing problem (VRP) \cite{gurtuna2003orbit}, and facility location problem (FLP) \cite{zhang2019optimal, shimane2024orbital}, to model satellite servicing missions as routing and scheduling tasks. However, adapting these terrestrial models to orbital missions introduces additional complexity because transfer costs depend on orbital dynamics rather than Euclidean or rectilinear distances.

 \citet{ghosh2010orbit} introduced an important shift in modeling satellite servicing problems by explicitly addressing their sequential decision-making nature through a Markov decision process (MDP) framework. This study recognized satellite failures as random, Poisson-distributed events, thereby emphasizing the stochastic nature of demand for servicing operations. The problem was formulated to maximize long-term economic returns, employing dynamic programming (DP) with policy iteration to derive optimal routing policies under uncertainty. However, the exponential growth of the state space limited the scalability of this exact DP solution.

 Several studies have advanced the optimization of multi-satellite OOS missions, addressing challenges such as task allocation, refueling, and scheduling under orbital perturbations.
 Hybrid and hierarchical metaheuristic methods, including particle swarm optimization \citep{zhang2012hybrid, zhang2014multispacecraft}, tabu search \citep{zhang2014multispacecraft}, and ant colony optimization \citep{zhang2019optimal}, have been applied to efficiently determine servicing sequences, resource allocation, and depot placement across various orbital regimes. Other studies have extended these methods to account for orbital perturbations and multi-servicer scenarios \citep{zhou2015mission, zhou2015optimal, zhang2016orbit, zhao2016optimal, han2019orbit, li2020optimal}. While these works establish a strong foundation for multi-satellite and multi-servicer optimization, they generally rely on deterministic planning and precomputed transfer costs, limiting their ability to handle random degradation and complex orbital dynamics.

\citet{sarton2021framework} introduce a logistics-based optimization framework for OOS under demand uncertainties, integrating a rolling horizon (RH) decision-making approach to jointly optimize both short-term operational scheduling and long-term strategic planning. This work was later extended to accommodate both low- and high-thrust propulsion systems and different orbital regimes \cite{sarton2022orbit}. \citet{sorenson2023multi} presented the first study to integrate moving tasks, moving refueling depots, and multiple orbits within a unified routing and scheduling framework for OOS, which was later extended by \citet{claret2025} to include maintenance planning. The problem was formulated as an MILP-based network flow model that accounts for servicer movement, task execution, and refueling logistics while imposing constraints on fuel availability, task deadlines, and the feasibility of orbital mechanics. More recently, the paper by \citet{lopez2024design} presents a reinforcement learning (RL)- and convex-optimization-based framework for optimizing multi-rendezvous maneuvers in spacecraft routing. Despite these advances, most existing frameworks rely on time-discretized formulations such as MILP or time-expanded networks, which significantly increase computational complexity and limit scalability for long-duration or asynchronous servicing missions.

Further, the planning and scheduling of OOS missions often involve various forms of uncertainty, ranging from stochastic service requests to complex orbital perturbations. Several studies incorporate demand uncertainty, such as modeling service needs using Poisson processes, as in \citet{ghosh2010orbit}, or employing RH frameworks to account for dynamically emerging requests \cite{sarton2021framework,sarton2022orbit}. Another significant contribution is by \citet{verstraete2018geosynchronous}, which highlights the tradeoff between economic feasibility and mission risk under uncertain demand for GEO servicing. Yet, despite these advances, the literature still lacks exhaustive treatments of sequential decision-making, in which actions must be continuously adapted over time.

A crucial aspect of OOS is that servicing missions are inherently sequential \cite{abdin2025}. Travel, servicing, maintenance, and waiting decisions change the system state and must also be adaptive to new service demands. To address this, we formulate the OOS planning problem as an event-based semi-Markov decision process (SMDP), in which decision epochs are separated by action-dependent durations. It is defined by its state, action, and reward spaces, which capture mission planning and quantify trade-offs among downtime, cost, and operational performance. Unlike traditional time-discretized models, our event-based SMDP approach advances time by the duration of each event, enabling asynchronous state transitions while naturally accommodating stochastic demands and adaptive replanning. The developed event-based SMDP model is solved using an event-based approximate dynamic programming (ADP) approach. ADP has previously been applied in other space logistics contexts, such as interplanetary mission planning \cite{chen2018optimization}, but its application to OOS mission planning remains largely unexplored.
 The primary contributions of this research are as follows:

\begin{itemize}
    \item \textbf{Event-based SMDP formulation for OOS:} A sequential decision-making model is developed in which mission time advances by variable durations, capturing the asynchronous nature of orbital transfers, maintenance, and idle periods. Duration-dependent discounting and within-event cost accrual are incorporated to account consistently for unequal event durations.
    \item \textbf{Explicit fuel-time tradeoff in action selection:} Rather than assuming a fixed minimum- $\Delta v$ transfer strategy, the servicing vehicle is given the choice among three orbital transfer modes that span the solution space, enhancing mission flexibility.
    \item \textbf{Condition-based maintenance (CBM) model:} A CBM strategy is proposed that incorporates a health-state degradation model, integrated with duration tracking, penalties for delayed service, and dynamic service times, so the framework distinguishes not only a satellite's current health level but also how long it has been there \cite{alvarezConditionBasedMaintenanceModel2020}. Combined with delay penalties and downtime costs, this drives the policy toward proactive preventive intervention before failure occurs.
    \item \textbf{Hierarchical post-decision ADP:} The solution combines an eight-level post-decision value hierarchy, WIMSE weighting, complete-episode backward returns, and two-event lookahead. The evaluation includes matched low-$\Delta v$ ADP and nearest-demand heuristics baselines, degradation sensitivity, a fixed-horizon unlimited-fuel diagnostic, a matched finite exact-DP benchmark, and training-stability experiments for 8, 12, and 15 satellites.
\end{itemize}

\section{Problem statement and mission architecture}\label{sec:3}
OOS mission planning involves sequential decision-making under uncertainty. Decisions such as when to travel, which satellite to service next, whether to wait, and how to allocate a limited propellant budget must be repeatedly solved over the mission horizon, with each action altering the system state and constraining the actions available at every future decision point. Satellite degradation and service demand evolve stochastically over time, requiring a decision-making framework that remains adaptive to outcomes that cannot be anticipated at the time of planning.

\begin{figure}[h!]
    \centering
 \includegraphics[clip, trim=   1cm 0cm 1cm 0cm, width=1.00\textwidth]{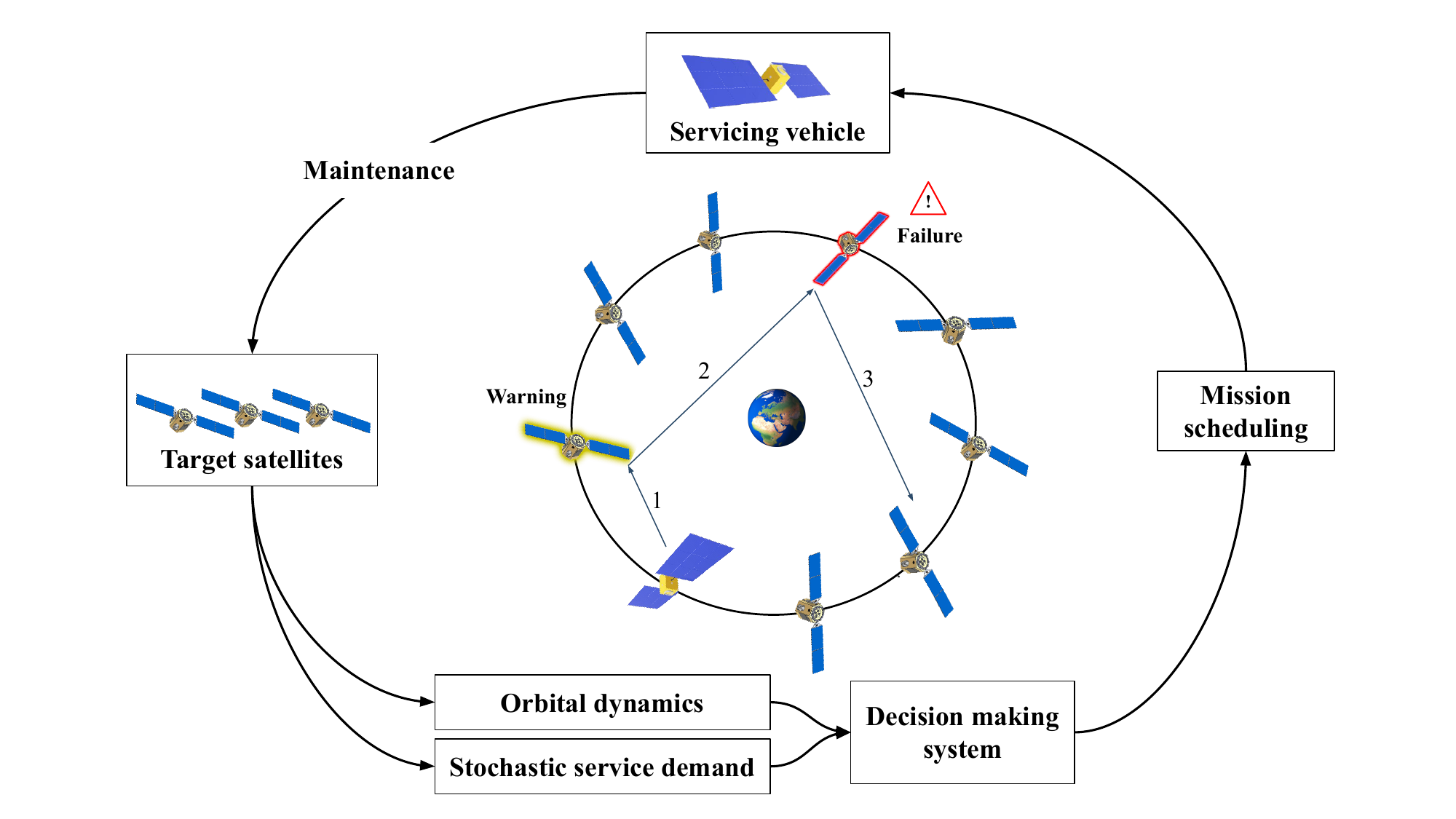}
    \caption{Framework of OOS maintenance mission}
    \label{fig:conops}
\end{figure}

The mission architecture considered in this work is a multi-satellite maintenance servicing (MSMS) mission, in which a single servicing vehicle sequentially provides maintenance services to multiple satellites within a constellation. The mission is inherently asynchronous because orbital transfers, servicing operations, and waiting periods require different durations. As a result, mission time progresses in variable increments determined by the duration of each activity.

At each decision point, the servicing vehicle observes the updated health states of all satellites and selects the next action according to the decision policy. As illustrated in Fig.~\ref{fig:conops}, the mission proceeds through a sequence of steps consisting of:

\begin{enumerate}
\item identifying satellites requiring maintenance,
\item evaluating candidate actions based on mission objectives and system state,
\item executing rendezvous and proximity operations to reach the selected satellite,
\item performing PM and CM for the required duration, and
\item transitioning to the next servicing decision.
\end{enumerate}

Formally, we consider a constellation of $m$ satellites indexed by $\mathcal{M} = \{1, \dots, m\}$, and a single servicing vehicle (SV) capable of performing maintenance operations. Each satellite $i \in \mathcal{M}$ is characterized by a health state $h^i \in \{0, 1, 2\}$, representing an as-good-as-new condition, a degraded warning state, and a failure state, respectively. These health states evolve stochastically over the mission duration and are assumed to be observable via telemetry data.

The SV is initially co-located with a satellite at location $\ell_0 \in \mathcal{M}$ and carries an initial propellant mass of $f_0$ in kg. A mission plan is represented as a sequence of discrete decision epochs indexed by $e = \{0, 1, 2, \dots\}$. At each decision point $e$, the SV selects an action $a_e$ from the feasible action set. The available actions fall into three categories:

\begin{itemize}
    \item Travel: an orbital transfer $\mathrm{Travel}(i, j, \delta_e)$ from the current satellite $i = \ell_e$ to a target satellite $j \in \mathcal{M}$, parameterized by a fuel-expenditure level $\delta_e \in \{\mathrm{low, med, high}\}$;
    \item Maintenance: a preventive maintenance (PM) or corrective maintenance (CM) action performed at the current satellite;
    \item Idle: a no-action decision in which the SV waits at its current location.
\end{itemize}

     Each action $a_e$ induces a variable duration $\Delta t_e > 0$, and travel actions additionally incur a propellant expenditure $m_p(a_e) > 0$. The absolute mission time at the start of a decision epoch $e$ is denoted $T_e$, and $f_e$ denotes the remaining propellant mass (kg) at that epoch. During the time interval $[T_e, T_{e+1}]$, all satellites continue to degrade stochastically according to the degradation model. The health state $h_e^i$ of satellite $i$ thus evolves over this time interval and is reset to state 0 upon the SV performing a maintenance action at the corresponding satellite's location.

     The SV has a finite propellant budget, and the mission terminates at a decision epoch $e=E$ when at least one satellite requires maintenance and the remaining propellant is insufficient to reach any satellite in need of service. The objective is to determine an adaptive policy that selects the action sequence ${a_0,a_1,...,a_E}$, comprising PM, CM, NA, and $\mathrm{Travel}(i, j, \delta_e)$ that minimizes propellant expenditure and mission time while maximizing constellation availability.

\section{Methodology}\label{sec:4}
This section presents a methodological framework for the MSMS planning problem based on an SMDP framework (Sec. \ref{sec:sequential_MDP}) and the stochastic degradation model (Sec. \ref{sec:degrade}) that governs satellite health transitions. We then define the orbital transfer logic used to estimate maneuver costs (Sec. \ref{sec:orb_dynamics}). Building on these, Section \ref{sec:event_based_mdp} formalizes the specific SMDP components, including the state and action spaces, the event-based transition dynamics, and the cost function.

\subsection{Sequential decision making: SMDP framework}\label{sec:sequential_MDP}
The MSMS mission planning problem is modeled as a semi-Markov decision process (SMDP) defined by the tuple $(\mathcal{S}, \mathcal{A}, \mathcal{T}, R)$. Here, $\mathcal{S}$ represents the state space, $\mathcal{A}$ denotes the action space, $\mathcal{T}(s' \mid s, a)$ is the state transition probability function, and $R(s, a)$ is the reward function.

The transition probability function $\mathcal{T}(s' \mid s, a)$ defines the probability of transitioning from state $s$ to state $s'$ given an action $a$. The reward function $R(s, a)$ provides the reward/cost incurred for taking action $a$ in state $s$.

  At each state, the agent selects an action, which leads to a transition to a new state according to the transition probabilities. After each action, the agent receives a reward. Policy $\pi(s, {a})$ denotes executing an action ${a} \in \mathrm{A}$ in state $s \in \mathrm{S}$. The value function of the policy is $V^\pi(s)$, which estimates the discounted reward when the system is in state $s$ and it follows policy $\pi$ thereafter. The objective of the decision model (agent) is to find an optimal policy $\pi^*$ that maximizes the expected discounted return over the mission horizon by balancing the revenue from repairs with the combined costs of satellite downtime, delayed servicing, propellant consumption, and maintenance operations. The decision epochs are separated by action-dependent durations
$\Delta t_e$; hence, the event-based formulation has semi-Markov timing. Accordingly, discounting is applied as a function of the elapsed event duration rather than once per decision event.

In our problem, the system state $s_e \in \mathcal{S}$ represents the state of all satellites in the network (their health and the time they've been in that state), as well as the status of the servicing vehicle and the fuel level. The state of the system can change with every action the agent takes. The servicing vehicle observes the current state $s_e$ and selects an action $a_e$ from the feasible action set.  The system then transitions to a new state according to the deterministic effects of the action and the stochastic evolution of satellite degradation.

\subsection{Satellite degradation model}\label{sec:degrade}

Unlike traditional refueling and repair missions, this study focuses on maintenance planning and follows a condition-based maintenance (CBM) approach \cite{alvarezConditionBasedMaintenanceModel2020}. Preventive maintenance (PM) is performed when a satellite reaches a degraded condition, while corrective maintenance (CM) is performed following failure. After either maintenance action, the serviced satellite is restored to the as-good-as-new condition (health state = \(0\)).

\begin{figure}[h!]
    \centering
    \includegraphics[clip, trim= 4.5cm 9cm 9cm 5.5cm,width=0.85\linewidth]{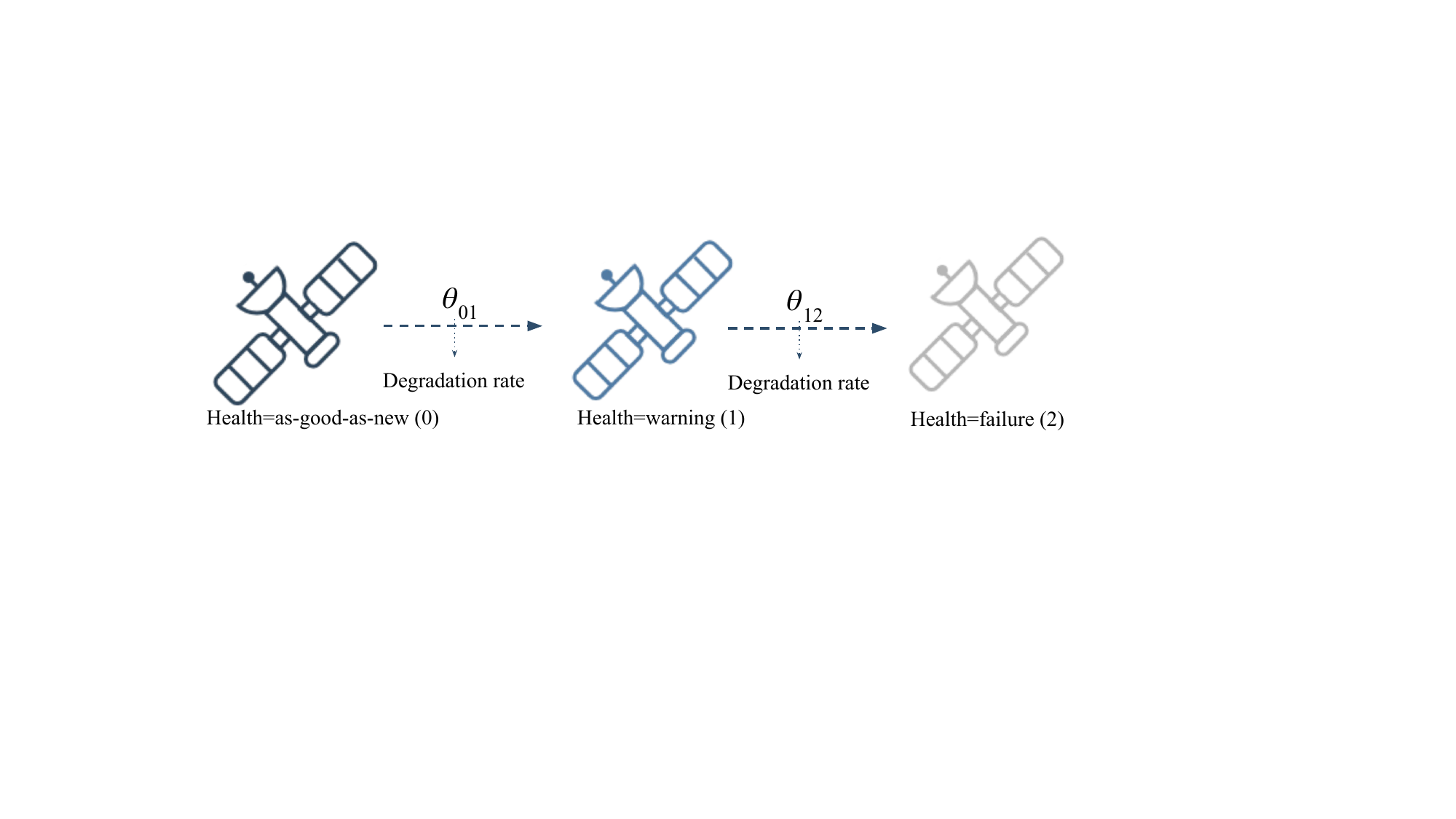}
    \caption{Markov chain degradation of satellite health state (Stochastic degradation depending on the current health state of the satellite and degrading with a given rate constant)}
    \label{fig:repair}
\end{figure}

Satellite degradation is modeled as a continuous-time Markov chain (CTMC) with three health states, as illustrated in Fig.~\ref{fig:repair}. In the absence of maintenance, degradation is unidirectional, where states \(0\), \(1\), and \(2\) respectively denote healthy, PM-needed, and CM-needed conditions, and \(\theta_{01}\) and \(\theta_{12}\) are the corresponding degradation rates.

Because actions in the event-based framework may have substantially different durations, the health-state transition probabilities are evaluated over the complete event duration \(\Delta t_e\). This allows a satellite to undergo more than one degradation transition during a single event. For a satellite initially in the healthy state and equal degradation rates, \(\theta_{01}=\theta_{12}=\theta\), the transition probabilities are

\begin{equation}\label{eq:transition_prob}
P_{00}=e^{-\theta\Delta t_e}, \qquad
P_{01}=\theta\Delta t_e\,e^{-\theta\Delta t_e}, \qquad
P_{02}=1-e^{-\theta\Delta t_e}(1+\theta\Delta t_e).
\end{equation}

Hence, during a sufficiently long event, a satellite may transition directly from the healthy state at the beginning of the event to the CM-needed state at the next decision epoch through successive \(0\rightarrow1\rightarrow2\) degradation transitions.

For heterogeneous degradation rates, \(\theta_{01}\neq\theta_{12}\), the probability of transitioning from state \(0\) to state \(1\) over the event duration is

\begin{equation}\label{eq:p01}
P_{01}(\Delta t_e)
=
\frac{\theta_{01}}
{\theta_{12}-\theta_{01}}
\left(
e^{-\theta_{01}\Delta t_e}
-
e^{-\theta_{12}\Delta t_e}
\right),
\end{equation}

with

\begin{equation}\label{eq:p00p02}
P_{00}(\Delta t_e)=e^{-\theta_{01}\Delta t_e},
\qquad
P_{02}(\Delta t_e)=1-P_{00}(\Delta t_e)-P_{01}(\Delta t_e).
\end{equation}

For a satellite initially in state \(1\), the degradation probabilities are

\begin{equation}\label{eq:p12}
P_{11}(\Delta t_e)=e^{-\theta_{12}\Delta t_e},
\qquad
P_{12}(\Delta t_e)=1-e^{-\theta_{12}\Delta t_e},
\end{equation}

while state \(2\) remains unchanged in the absence of maintenance.

\subsection{Integration of travel dynamics into the SMDP}\label{sec:orb_dynamics}
The travel costs and durations between satellites depend on orbital dynamics, making transfer optimization integration into the decision-making framework essential for realistic mission planning. The primary challenge in integrating orbital mechanics into a sequential decision-making framework is the infinite solution space of the Lambert problem and phasing maneuvers. The transfer model in the current study assumes circular Keplerian orbits and neglects orbital perturbations. This requires modeling phasing maneuvers between satellites. Such transfers exhibit a decreasing $\Delta v$–time trade-off curve. Assuming a fixed minimum $\Delta v$ strategy ignores this trade-off entirely and limits the policy's ability to respond urgently when the scenario demands it. This tradeoff helps balance propellant conservation and the timely maintenance of multiple satellites. Further, different actions induce different durations, demanding a framework that can handle variable durations within the sequential planning.
This study addresses both challenges by discretizing the transfer solution space into different fuel modes the agent can choose from and adopting an event-based mission representation.

\begin{itemize}
    \item Flexible time: OOS is inherently asynchronous, as actions induce state transitions with variable and state-dependent durations. Consequently, fixed-time-step formulations are inadequate, whereas event-based representations enable the optimization framework to properly capture the coupling between action duration, fuel consumption, and mission evolution.
    \item Action selection: Enabling the agent to explicitly select among multiple travel modes, while optimizing long-term mission objectives, is essential for capturing fuel–time trade-offs and their impact on downstream scheduling decisions.
\end{itemize}
Specifically, for each transfer between satellites \(i\) and \(j\), candidate phasing solutions are evaluated over increasing transfer durations, starting from a minimum considered flight time of 2 days. The shortest-duration solution defines the high-propellant mode. The transfer duration is then increased until the relative reduction in \(\Delta v\) from a further increase in time of flight is 5\% or less; this point is selected as the low-propellant mode, representing the region of diminishing propellant-saving returns. The medium-propellant mode is selected at the midpoint of the transfer durations for the high- and low-propellant modes.
 At any instant, if an SV decides to travel from a location $i$ to location $j$, the three travel modes are summarized in Table \ref{tab:travel-actions-fuel}, and the interpretation is given. We use travel modes to represent or discretize the travel options into a finite number of actions for the SMDP.
\begin{table}[h!]
\centering
\caption{Travel actions by propellant level and description.}
\label{tab:travel-actions-fuel}
\begin{tabular}{lcl}
\hline
Action & Fuel level & Interpretation \\
\hline
$\mathrm{Travel}(i, j, low)$  & \texttt{low}  & Low propellant, high time-of-flight \\
$\mathrm{Travel}(i, j, med)$  & \texttt{med}  & Balanced propellant/time \\
$\mathrm{Travel}(i, j, high)$ & \texttt{high} & High propellant, low time-of-flight \\
\hline
\end{tabular}
\end{table}

\subsection{Event-based satellite servicing model}\label{sec:event_based_mdp}

In the proposed formulation, mission evolution is represented using an event-based decision process. Let $e \in \{ 0, 1, 2, \dots \}$, denote the event index. Each event corresponds to the completion of an activity by the servicing vehicle (e.g., travel, maintenance, or idle), after which the system state is observed and a new action is selected. The MSMS problem defined in Section~\ref{sec:3} is formulated as an event-based SMDP, whose state (Sec.~\ref{sec:mdp_state}), action space (Sec.~\ref{sec:mdp_action}), arrival of new information (Sec.~\ref{sec:demand}), state transition (Sec.~\ref{sec:transtion_state}) and cost function (Sec.~\ref{sec:cost_func}) are defined below.
\subsubsection{State}\label{sec:mdp_state}
At event epoch $e$, the SMDP state is defined as
\begin{equation}
s_e=(H_e,\hat{\mathbf t}_e^i,\ell_e,f_e,T_e),
\end{equation}
where $H_e=(h_e^i)_{i\in\mathcal M}$ is the satellite health vector, $\hat{\mathbf t}_e^i$ contains the exact continuous ages in the current nonhealthy states, $\ell_e$ is the servicing-vehicle location, $f_e$ is the continuous remaining propellant, and $T_e$ is the elapsed mission time. Aggregation is applied only when the approximate post-decision value function is updated.
\subsubsection{Action space}\label{sec:mdp_action}
At each decision epoch, the SV can select one of the following actions: NA, PM, CM, or travel to a particular satellite. At event $e$, the feasible action set $\mathcal{A}(s_e)$ is
\[
\mathcal{A}(s_e)\;=\;\{\text{NA},\,\text{PM},\,\text{CM}\}\;\cup\;
\Big\{\text{Travel}(i, j, \delta_e)\ \Big|\ i\neq j,\ \delta_e\in\{\text{low},\text{med},\text{high}\}\ \Big\}.
\]
where NA: no action (SV remains idle at $\ell_e$), PM: preventive maintenance at the current location ($j=\ell_e$), CM: corrective maintenance at the current location ($j=\ell_e$), $\mathrm{Travel}(i, j, \delta_e)$: transfer from satellite $i=\ell_e$ to $j\neq i$ using different fuel levels for orbital transfer $\delta_e$.
 Both the time required to execute PM/CM and the travel time between satellites are explicitly modeled. Each action induces an event duration given as $\Delta t_e>0$ (e.g., maneuver time or service time), and drives degradation. For a travel action, $\Delta t_e$ is the transfer time from the current location $\ell_e$ to the destination $j_e$, determined by the selected travel mode $\delta_e\in\{\text{low, med, high}\}$. For a maintenance action, $\Delta t_e$ equals the corresponding service time, given by fixed durations $\tau_{\mathrm{PM}}$ (preventive) or $\tau_{\mathrm{CM}}$ (corrective). Finally, under an idle/no-action decision, the system advances by a constant waiting time $\tau_{\mathrm{idle}}$.
\subsubsection{Arrival of uncertain demand after the action ($\omega$)}\label{sec:demand}
In the event-based formulation, an action $a_e$ is executed over an event duration $\Delta t_e>0$. During this elapsed time, new exogenous information arrives.  $\omega_{e+1}$ denotes the random outcomes observed after executing $a_e$, which captures the maintenance alerts due to stochastic degradation. The exogenous information
$\omega_{e+1}$ represents the health outcome at the end of the event is

\begin{equation}
\omega_{e+1}
=
[\omega_{e+1}^1,\ldots,\omega_{e+1}^m],
\qquad
\omega_{e+1}^i\in\{0,1,2\},
\end{equation}

where the outcome for each satellite is sampled from the corresponding
row of the duration-dependent transition matrix
$P(\Delta t_e)$, given in the Eqs. \eqref{eq:transition_prob} \& \eqref{eq:p12} for homogeneous degradation rates, and Eqs \eqref{eq:p01},\eqref{eq:p00p02}, \& \eqref{eq:p12} for heterogeneous degradation rates.
\subsubsection{State transition (from $s_e$ to $s_{e+1}$)}\label{sec:transtion_state}
The state transition function defines the transition from one state at an event $e$ to the next state at event $e+1$. The transition is given as

\begin{equation}\label{eq:transition}
s_{e+1} = S_M\!\left(s_e, a_e, \omega_{e+1}\right).
\end{equation}

 As given in the transition Eq. \eqref{eq:transition}, the next state depends on the action taken and the uncertain demand obtained after taking it.
 The event convention is
\begin{equation}
s_e\xrightarrow{a_e}s_e^x\xrightarrow{\omega_{e+1}}s_{e+1}.
\end{equation}
The deterministic post-decision state $s_e^x$ records the selected event type, target or travel mode, duration, updated deterministic location and fuel, and, for maintenance, the target's pre-service health and age. The random variable \(\omega_{e+1}\) represents the realized degradation trajectories during event \(e\), including the times at which health-state transitions occur. Given \(s_e^x\) and \(\omega_{e+1}\), the simulator determines the health vector at the next decision epoch, the time elapsed since each satellite’s most recent health-state transition, and the delay and downtime costs accumulated along the realized trajectories.
\subsubsection{Cost function}\label{sec:cost_func}

The immediate reward associated with event \(e\) combines: (i) the service benefit \(r_{\mathrm{PM}}\) or \(r_{\mathrm{CM}}\) obtained when preventive or corrective maintenance is completed, respectively; (ii) a travel cost proportional to the propellant consumed, with coefficient
\(c_{\mathrm{travel}}\) (given as a cost per kg of fuel), (iii) a delayed-service penalty with coefficient
\(c_{\mathrm{penalty}}^i\), applied after satellite \(i\) has remained in its
current degraded condition longer than the tolerance \(T_w\); (iv) a
depreciation cost \(c_{\mathrm d}\) per day, accrued during travel and maintenance; this coefficient is defined as the ratio of the total servicing vehicle cost ($C_{\text{SV}}$) to its assumed operational lifetime, (v) a
downtime cost \(c_{\mathrm{down}}\), accrued while a satellite is in the
failed state; and (vi) the fixed maintenance costs \(c_{\mathrm{PM}}\) and
\(c_{\mathrm{CM}}\).

Let \(\Delta t_e\) denote the duration of event \(e\). Costs that accrue
continuously during the event are discounted using
\begin{equation}\label{eq:discounted_duration}
\Phi(\Delta t_e)
=
\int_0^{\Delta t_e}e^{-\beta u}\,du
=
\frac{1-e^{-\beta\Delta t_e}}{\beta},
\qquad
\beta=-\ln(\gamma).
\end{equation}

The event reward is
\begin{small}
\begin{equation}\label{eq:event_cost}
R_e(s_e,a_e)=
\begin{cases}
-c_{\mathrm{travel}}
 \Delta m_{p,\ell_e\rightarrow j}^{\delta_e}
-c_{\mathrm d}\Phi(\Delta t_e)
-P_e^{\mathrm{PM}}
-P_e^{\mathrm{CM}}
-P_e^{\mathrm{down}},
& \text{if Travel to }j,\\[8pt]

\gamma^{\Delta t_e}r_{\mathrm{PM}}
-c_{\mathrm{PM}}
-c_{\mathrm d}\Phi(\Delta t_e)
-P_e^{\mathrm{PM}}
-P_e^{\mathrm{CM}}
-P_e^{\mathrm{down}},
& \text{if PM and }\ell_e=j,\\[8pt]

\gamma^{\Delta t_e}r_{\mathrm{CM}}
-c_{\mathrm{CM}}
-c_{\mathrm d}\Phi(\Delta t_e)
-P_e^{\mathrm{PM}}
-P_e^{\mathrm{CM}}
-P_e^{\mathrm{down}},
& \text{if CM and }\ell_e=j,\\[8pt]

-P_e^{\mathrm{PM}}
-P_e^{\mathrm{CM}}
-P_e^{\mathrm{down}},
& \text{if NA (idle)}.
\end{cases}
\end{equation}
\end{small}

Here, \(h_e^i(u)\in\{0,1,2\}\) denotes the health state of satellite \(i\)
at time \(u\) during event \(e\). The variable
\(\hat{t}_e^i(u)\) is the continuous time spent in the current degraded health state. It increases during the event and is reset to zero when the satellite enters a new health state.

The PM-delay penalty is
\begin{equation}\label{eq:pm_delay_penalty}
P_e^{\mathrm{PM}}
=
\sum_{i\in\mathcal M}
\kappa_{\mathrm{PM}}c_{\mathrm{penalty}}^i
\int_0^{\Delta t_e}
e^{-\beta u}
\mathbf{1}
\left\{
h_e^i(u)=1,\;
\hat{t}_e^i(u)>T_w
\right\}
\,du.
\end{equation}

The CM-delay penalty is
\begin{equation}\label{eq:cm_delay_penalty}
P_e^{\mathrm{CM}}
=
\sum_{i\in\mathcal M}
c_{\mathrm{penalty}}^i
\int_0^{\Delta t_e}
e^{-\beta u}
\mathbf{1}
\left\{
h_e^i(u)=2,\;
\hat{t}_e^i(u)>T_w
\right\}
\,du.
\end{equation}

The downtime penalty is
\begin{equation}\label{eq:downtime_penalty}
P_e^{\mathrm{down}}
=
\sum_{i\in\mathcal M}
c_{\mathrm{down}}
\int_0^{\Delta t_e}
e^{-\beta u}
\mathbf{1}
\left\{
h_e^i(u)=2
\right\}
\,du.
\end{equation}

The service benefit is realized at maintenance completion and is
therefore discounted by $\gamma^{\Delta t_e}$ relative to the start of the event. The fixed maintenance cost is charged when the action is selected. A satellite’s health can vary over the course of an event, and the associated delay and downtime costs are assessed based on the health states actually observed during that event. However, these changes do not introduce additional decision epochs. The next servicing decision is made only after the event is completed. For the satellite undergoing maintenance, repair occurs at the end of the maintenance event, and its delay and downtime costs continue to accrue until maintenance is completed.

The per-event immediate reward $R_e(s_e,a_e)$ is defined by Eq.~\eqref{eq:event_cost}, where costs enter as negative terms and service benefits as positive terms, so that the policy maximizes the expected discounted sum of $R_e(s_e,a_e)$. The delay and downtime penalties are evaluated over all satellites in the constellation, while the travel, depreciation, and maintenance terms depend on the selected action.
The factor $\kappa_{\text{PM}} \in (0,1)$ weights PM-stage (warning) delay penalties below failure-stage delay penalties, reflecting the lower operational severity of a delayed preventive intervention relative to a delayed corrective one. We further note that the service benefits are set equal ($r_{\text{PM}} = r_{\text{CM}}$); the policy's preference for preventive over corrective intervention is therefore driven not by a differential service reward but by the avoided downtime and delay penalties, together with the lower fixed cost of preventive maintenance relative to corrective maintenance ($c_{\text{PM}} < c_{\text{CM}}$).

\begin{figure}[h!]
    \centering
\includegraphics[width=0.9\linewidth]{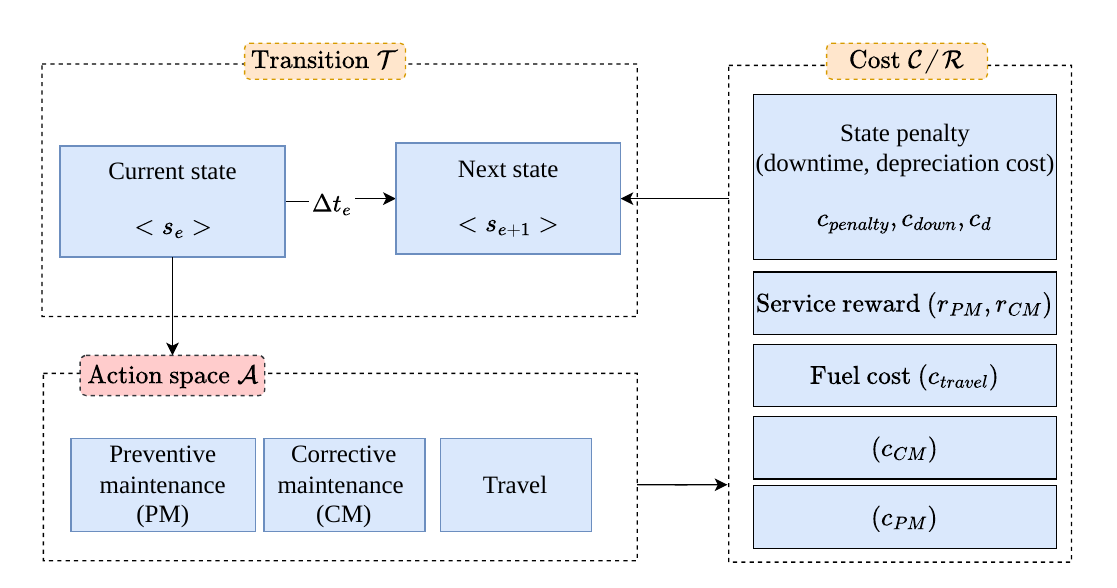}
    \caption{On-orbit servicing problem reformulated as an SMDP}
    \label{fig:oosasMDP}
\end{figure}
Finally, combining all these elements, the SMDP representation of our current problem is shown in Figure \ref{fig:oosasMDP}. At each decision epoch, the agent observes the current state $s_e$ and selects an action from the action space $\mathcal{A}$, which drives the system to the next state $s_{e+1}$ over an elapsed duration $\Delta t_e$. Each action simultaneously generates an immediate cost or reward composed of several terms, as shown in the figure. Generally, this results in large state and action spaces and cannot be solved exactly using dynamic programming (DP). ADP is a modeling framework, based on DP, that offers several strategies for addressing the curse of dimensionality in large, stochastic optimization problems \cite{powell2007approximate}. The detailed description of how this is solved using ADP is further discussed in Section \ref{sec:5}.
\section{Solution algorithm: approximate dynamic programming}\label{sec:5}
Approximate dynamic programming (ADP) provides a scalable alternative by replacing exact value functions with learned approximations and by using simulations. Rather than enumerating all possible future realizations of stochastic degradation, ADP learns from complete simulated trajectories and sampled-return updates.

A key modeling choice in our ADP framework is the separation of deterministic system evolution from stochastic exogenous information. Orbital transfers, maintenance actions, fuel consumption, and time advancement are fully determined once a decision is selected, whereas satellite degradation evolves stochastically over the resulting event duration. Introducing a post-decision state allows the deterministic effects of a decision to be applied first, while deferring the realization of uncertainty to a subsequent step. This separation eliminates the need to integrate over all possible stochastic outcomes when evaluating actions, enabling simulation-based value-function learning.
\subsection{Post-decision state and transition function}
Given pre-decision state $s_e$ and action $a_e$,  the system undergoes a deterministic update over $\Delta t_e$; the post-decision state $s_e^x$ is the state after applying $a_e$ and consuming time/fuel, but before new exogenous information arrives ($\omega_{e+1}$). The transition from $s_e$ to $s^x_e$ is first explained, followed by the transition due to random information leading to the next pre-decision state ($s_{e+1}$). We express our transition from state $s_e$ with action $a_e$ to the post-decision state $s_e^x$ as
\begin{equation}\label{eq:post_decision_state}
    s_e^x = S^{M,x}(s_e,a_e)
\end{equation}
where $S^{M,x}$ refers to the deterministic state transition function.
The post-decision state contains the
updated location, fuel, elapsed time, and the deterministic completion effect
of the action. It also retains a pending-event descriptor containing the event
type, target or transfer mode, duration, and, for maintenance, the target's
health state and age at service start. The exact continuous health-state ages
$\hat t_e^i$ and remaining propellant $f_e$ are retained by the simulator;
discretization is used only for the approximate value-function keys described
below.

\subsubsection{Deterministic transition}
\noindent If $a_e\in\{\mathrm{PM},\mathrm{CM}\}$ is applied at the current location $\ell_e$, the serviced satellite is restored to as-good-as-new health state as
\begin{equation}\label{health_update}
h_{e+1}^{x,i} \;=\;
\begin{cases}
0, & \text{if } i= \ell_e \text{ and } a_e\in\{\mathrm{PM},\mathrm{CM}\},\\
h_e^{i}, & \text{otherwise}.
\end{cases}
\end{equation}

\noindent The time spent in each state is computed as
\begin{equation}\label{exogen}
\hat t_{e}^{\,x,i} \;=\;
\begin{cases}
0, & \text{if } h_{e+1}^{x,i} = 0 ,\\[3pt]
\hat t_{e}^i + \Delta t_e, & \text{if } h_{e+1}^{x,i} = h_e^{i} \neq 0,\\[3pt]
\end{cases}
\end{equation}
Let $\hat t_{e}^i$ denote the continuous time satellite $i$ has spent in its current health state prior to the event. Over the event, if the satellite has just been restored by a maintenance action, the timer is reset to zero since the satellite enters the as-good-as-new condition; if the satellite remains in the same health state as before the event, the elapsed time simply accumulates by adding the event duration $\Delta t_e$.

The SV's location is updated deterministically based on the action taken as
\begin{equation}\label{servicer_loc}
\ell_{e+1}^{x} \;=\;
\begin{cases}
j_e, & \text{if } a_e=\mathrm{Travel}(\ell_e, j_e, \delta_e),\\
\ell_e, & \text{otherwise}.
\end{cases}
\end{equation}
If the selected action is a travel maneuver to satellite $j_e$, the vehicle's location is updated to $j_e$ upon completion of the transfer; otherwise, the location remains unchanged.

\noindent Similarly, let $ f_e$ denote the continuous remaining propellant prior to the event. The propellant is deterministically reduced by the maneuver cost $m_p(a_e)$ as
\begin{equation}\label{servicer_fuel}
f_{e+1}^{\,x} \;=\;  f_e \;-\; m_p(a_e),
\end{equation}
where $m_p(a_e)$ is the propellant required by $a_e$ (computed via the rocket equation from the maneuver's $\Delta v$).
\subsubsection{Exogenous information}
Given $s_e \xrightarrow{a_e,\ \Delta t_e}$ $s_e^x$ (deterministic), and then applying $\omega_{e+1}$ for the complete state transition from  $s_e^x \xrightarrow{\omega_{e+1},\ \Delta t_e}$ $s_{e+1}$, to arrive at the next pre-decision state.
\begin{equation}\label{eg:state_update}
h_{e+1}^i =
\begin{cases}
0, & \text{if } i=j_e
\text{ and } a_e\in\{\mathrm{PM},\mathrm{CM}\},\\[3pt]
\omega_{e+1}^i, & \text{otherwise},
\end{cases}
\end{equation}
The satellite's health is updated after incorporating the stochastic degradation (Eq. \eqref{eg:state_update}).
where $\omega_{e+1}^i$ is the realized health state at the end of the event sampled
from the CTMC transition kernel over $\Delta t_e$. Consequently, a
satellite may undergo successive degradation transitions during a single event, including a transition from state 0 at the start of the event to
state 2 at the next decision epoch. The time in the degraded health state is updated as
\begin{equation}\label{eq:time_update}
\hat{t}_{e+1}^i =
\begin{cases}
0, & \text{if } h_{e+1}^i = 0,\\
\hat{t}_e^i + \Delta t_e,
& \text{if } h_{e+1}^i = h_e^i \neq 0,\\
\Delta t_e-u_{e,\mathrm{last}}^i,
& \text{otherwise},
\end{cases}
\end{equation}
where $u_{e,\mathrm{last}}^i$ is the time of the last degradation
transition of satellite $i$, measured from the start of event $e$.
The age therefore resets at the transition instant and increases
during the remaining event duration.
\subsection{ADP framework}
\noindent For ADP applications, Bellman's equation in expectational form is
\begin{equation}
V_e(s_e)=
\max_{a_e\in\mathcal{A}_e}
\left(
R_e(s_e,a_e)
+\gamma^{\Delta t_e}
\mathbb{E}_{\omega}\left[
V_{e+1}(s_{e+1}\mid s_e,a_e,\omega_{e+1})
\right]
\right),
\label{eq:adp_bellman}
\end{equation}
where the formulation is indexed by decision events. Here, $V_e(s_e)$ is the
value of state $s_e$, $\mathcal{A}_e$ is the set of feasible actions,
$R_e(s_e,a_e)$ is the event reward associated with action $a_e$, and
$\gamma^{\Delta t_e}$ discounts the future value according to the duration
$\Delta t_e$ of the selected action. The random variable $\omega_{e+1}$
represents the uncertain satellite health evolution between events $e$ and
$e+1$. The resulting policy $a_e^\pi(s_e)$ maps each state to a selected
action.

The value-function approximation is maintained over post-decision states. Following the standard post-decision-state formulation, the
relation between the post- and pre-decision value functions is
\begin{equation}
V_{e-1}^x(s_{e-1}^x)
=
\mathbb{E}^{\omega}\left[V_e(s_e)\right].
\label{eq:post_value}
\end{equation}
Substituting the decision problem into this relation gives
\begin{equation}
V_{e-1}^x(s_{e-1}^x)
=
\mathbb{E}_{\omega}\left[
\max_{a_e\in\mathcal{A}_e}
\left(
R_e(s_e,a_e)
+\gamma^{\Delta t_e(a_e)}
V_e^x\left(s_e^x\mid s_{e-1}^x,\omega\right)
\right)
\right].
\label{eq:post_decision_bellman}
\end{equation}
ADP approximates this expectation using simulated health outcomes and updates
the value estimate of the visited post-decision states.
\begin{figure}[htbp!]
    \centering
    \includegraphics[clip, trim=   4cm 2.5cm 3cm 2cm, width=\linewidth]{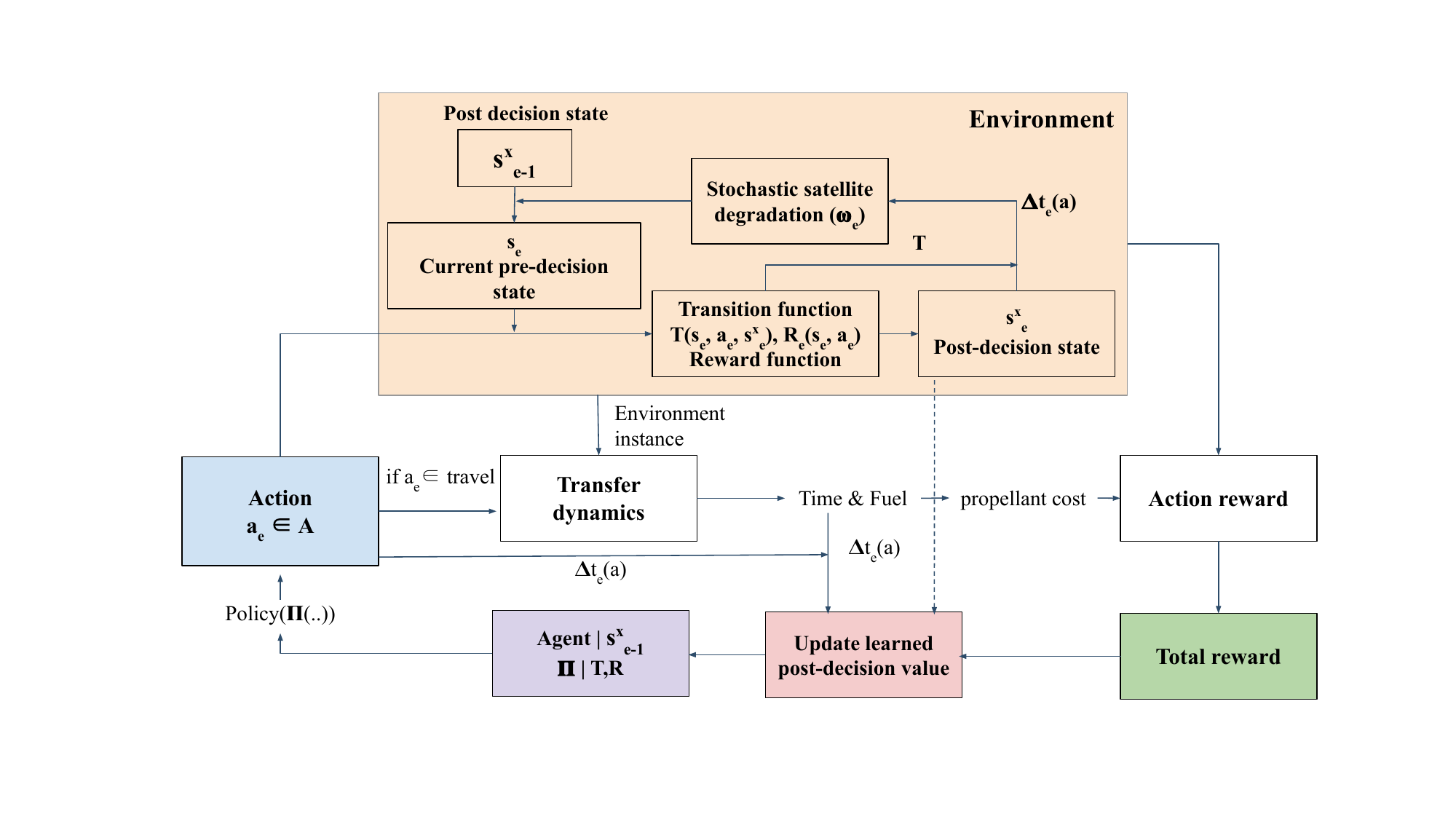}
    \caption{Event-based ADP framework for the satellite servicing problem under stochastic demands}
    \label{fig:model_framework}
\end{figure}
Figure \ref{fig:model_framework} illustrates the event-based post-decision ADP framework, separating the deterministic effects of actions from stochastic satellite degradation. Event rewards and transition states are used to update the post-decision value approximation, which guides subsequent action selection.

In the implementation, the event reward is written as $R_e(s_e,a_e)=\bar R(s_e,a_e)+\Delta R_e^{\omega}$, where $\bar R(s_e,a_e)$ is the part determined when the action is selected, and $\Delta R_e^{\omega}$ adjusts the delay and downtime costs to the health path realized during the event.

\subsubsection{Post-decision value approximation}\label{sec:pd_value_app}
The simulator continues to use the full state, including continuous age and
fuel values. Aggregation is used only to store and retrieve the approximate
post-decision value. Following the multiple-aggregation method of
\citet{george2008value}, let
\begin{equation}\label{eq:aggregation_key}
k_e^{(g)}=\phi_g(s_e^x),\qquad g=0,\ldots,7,
\end{equation}
where $\phi_g$ maps $s_e^x$ to a value-table key at aggregation level $g$.
Level~0 retains the most state information, and each higher level groups a
larger set of similar states. In addition to health, age, location, and fuel
information, the finer keys retain information about the selected action: its
type, target, transfer mode, and duration and, for maintenance, the target's
health and age at the start of service. This action information is gradually
reduced at the broader levels. The eight levels are described in
Appendix~\ref{app:aggregation_hierarchy}.

Every visited post-decision state provides the same sampled value observation
to one matching cell at each level. For the cell at level $g$, let $N_g$ be
the observation count, $\bar V_g^x$ the sample mean, and $S_g^2$ the sample
variance. A cell is supported after it has received at least 10 observations.
Once the Level~0 cell is supported, it is used as the reference, and the
estimated mean-squared error of level $g$ is
\begin{equation}\label{eq:wimse_mse}
\widehat{\mathrm{MSE}}_g=
\frac{S_g^2}{N_g}+\left(\bar V_g^x-\bar V_0^x\right)^2.
\end{equation}
The first term represents sampling variation, while the second represents the
difference between the level-$g$ estimate and the finest estimate. The
supported estimates are combined using the weighted inverse estimated
mean-squared-error method (WIMSE) of
\citet{george2008value}
\begin{equation}\label{eq:wimse_weight}
w_g=\frac{\widehat{\mathrm{MSE}}_g^{-1}}
{\displaystyle\sum_{q\in\mathcal G_e^{\mathrm{eligible}}}
\widehat{\mathrm{MSE}}_q^{-1}},
\qquad
\widehat V^x(s_e^x)=
\sum_{g\in\mathcal G_e^{\mathrm{eligible}}}w_g\bar V_g^x,
\end{equation}
where $\mathcal G_e^{\mathrm{eligible}}$ is the set of levels whose matching
cells are supported. A level with lower estimated error receives a larger
weight. Until Level~0 is supported, the finest supported level is used. If two
levels contain exactly the same observations, that estimate is counted only
once.

\subsubsection{Sampled-return update and action selection}
A complete training episode is first simulated and then processed backward.
Let $E$ be the number of events in the episode and set $\widehat G_E=0$ at the
terminal state. The sampled post-decision and pre-decision returns are
\begin{equation}\label{eq:backward_return}
\widehat G_e^x=\Delta R_e^{\omega}
+\gamma^{\Delta t_e}\widehat G_{e+1},
\qquad
\widehat G_e=\bar R(s_e,a_e)+\widehat G_e^x.
\end{equation}
Here, $\widehat G_e^x$ is the observation used to update the post-decision
value tables, and $\widehat G_e$ is the complete sampled return from the
pre-decision state. At every aggregation level, the sample mean of the
matching cell is updated by
\begin{equation}\label{eq:td_update}
N_g\leftarrow N_g+1,
\qquad
\bar V_g^x\leftarrow\bar V_g^x+
\frac{\widehat G_e^x-\bar V_g^x}{N_g}.
\end{equation}
The sample variance is updated at the same time. The effective step size is
$1/N_g$, so no separate step size parameter is required.
When all satellites are healthy, each feasible action is evaluated
using the one-event score
$Q(s_e,a)=\bar R(s_e,a)+\widehat V^x(S^{M,x}(s_e,a))$.
Since deterministic lookahead predicts no new maintenance demand
from an all-healthy constellation, one-event evaluation is used
in these states to reduce computational effort. When at least one
satellite requires maintenance, the action-selection score is
$Q(s_e,a)=Q_2(s_e,a)$, where the deterministic two-event score is

\begin{equation}\label{eq:two_step_score}
Q_2(s_e,a)
=
\bar R(s_e,a)
+
\gamma^{\Delta t(s_e,a)}
\max_{a_{e+1}\in\mathcal A(\widetilde s_{e+1}(a))}
\left\{
\bar R(\widetilde s_{e+1}(a),a_{e+1})
+
\widehat V^x
\left(
S^{M,x}(\widetilde s_{e+1}(a),a_{e+1})
\right)
\right\}.
\end{equation}
Here, $\widetilde s_{e+1}(a)$ denotes the next pre-decision state
predicted without stochastic degradation, $\Delta t(s_e,a)$ is the duration of the candidate first
action, $a_{e+1}$ is the second predicted action, and
$\widehat V^x$ is the learned post-decision value approximation.
The latter accounts for the second event's reward correction and
discounted continuation, consistent with
Eq.~\eqref{eq:backward_return}.

If the nominal successor is terminal, or no second action is
available, the branch is truncated after the first action and
scored as
\begin{equation}\label{eq:two_step_boundary}
Q_2(s_e,a)
=
\bar R(s_e,a)
+
\widehat V^x(S^{M,x}(s_e,a)).
\end{equation}

Only the first action is executed. After its stochastic outcome
is observed, the lookahead is repeated from the resulting
pre-decision state. For the limited-fuel case, an episode ends when the remaining fuel cannot support any feasible route that reaches and completes a required service. For the unlimited-fuel case, an episode ends at the specified time horizon. Algorithm~\ref{alg:adp_event_forward} summarizes the training procedure.

\begin{algorithm}[H]
\caption{Event-based post-decision ADP with multiple aggregation}
\label{alg:adp_event_forward}
\DontPrintSemicolon

Initialize the eight value tables and their statistics\;

\For{each training episode $n$}{
  set $\varepsilon_n$, initialize $s_0$, set $e=0$, and create an empty event record\;

  \While{the terminal condition is not reached}{
    construct the feasible action set $\mathcal A(s_e)$\;

  \For{each $a\in\mathcal A(s_e)$}{
  set $Q(s_e,a)=\bar R(s_e,a)
  +\widehat V^x(S^{M,x}(s_e,a))$\;

  \If{maintenance demand is present}{
    construct
    $\widetilde s_{e+1}(a)=S_M(s_e,a,\omega_{e+1}^{0})$\;

    \If{the nominal successor is nonterminal and a second action is feasible}{
      set $Q(s_e,a)=Q_2(s_e,a)$ using
      Eq.~\eqref{eq:two_step_score}\;
    }
  }
}

    with probability $\varepsilon_n$, select $a_e$ randomly
    from $\mathcal A(s_e)$; otherwise, select
    $a_e\in\arg\max_{a\in\mathcal A(s_e)}Q(s_e,a)$\;

    form the selected post-decision state
    $s_e^x=S^{M,x}(s_e,a_e)$\;

    execute only $a_e$, simulate health degradation,
    and obtain $s_{e+1}$ and $\Delta R_e^\omega$\;

    store $(s_e^x,\bar R(s_e,a_e),\Delta R_e^\omega,
    \Delta t_e,s_{e+1})$\;
    set $e\leftarrow e+1$\;
  }

  set $E=e$ and $\widehat G_E=0$\;

  \For{$e=E-1,\ldots,0$}{
    compute $\widehat G_e^x$ and $\widehat G_e$
    using Eq.~\eqref{eq:backward_return}\;

    \For{$g=0,\ldots,7$}{
      update the matching cell $\phi_g(s_e^x)$ using
      Eq.~\eqref{eq:td_update} and its sample variance\;
    }
  }
}

Return the learned value tables and the resulting greedy policy\;
\end{algorithm}

\section{Case studies and parameters}\label{sec:6}
\subsection{Case studies}
We evaluate the proposed MSMS framework in two orbital regimes of interest: medium Earth orbit (MEO) and geostationary Earth orbit (GEO). These regions host a large fraction of operational satellites (roughly 145 in MEO and 590 in GEO at present), exhibit comparatively stable dynamics, and incur higher replacement costs than LEO, making them attractive for OOS missions. Orbital data used in this study are obtained from CelesTrak~\cite{celestrak}.
\begin{figure}[htbp!]
    \centering
    \begin{subfigure}[t]{0.45\linewidth}
        \centering
\includegraphics[width=\linewidth]{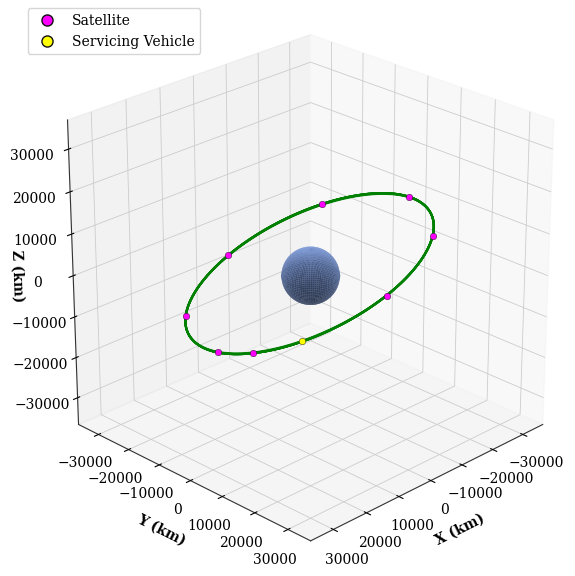}
        \caption{MEO}
        \label{fig:MEO}
    \end{subfigure}
    \hfill
    \begin{subfigure}[t]{0.45\linewidth}
        \centering
\includegraphics[width=\linewidth]{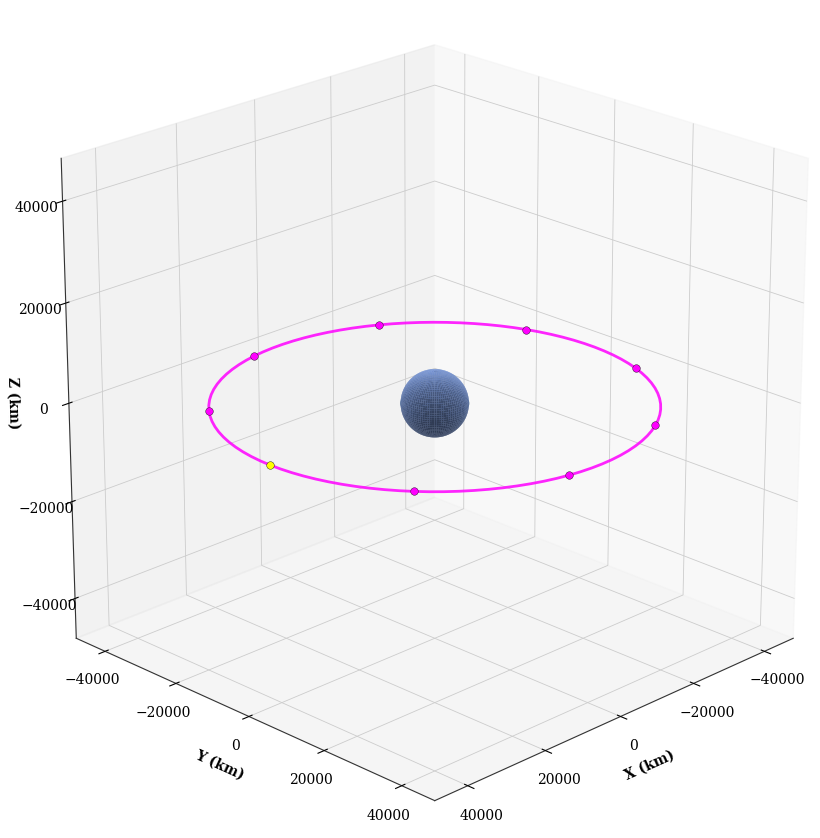}
    \caption{GEO}
        \label{fig:GEO}
    \end{subfigure}
    \caption{Representative circular-orbit constellations considered for the study.}
\label{fig:constellations}
\end{figure}
A notional MEO constellation comprises 27 satellites distributed across three orbital planes with distinct right ascensions of the ascending node (RAANs) similar to the Galileo constellation \cite{mozo2001galileo}. Each orbital plane contains nine satellites with an orbital period of approximately 14 hours. In this study, we considered one of those three orbits as a case study in MEO. For comparison, we consider a representative GEO constellation with 9 satellites distributed along the equatorial GEO orbit. These constellation sizes are selected to reflect typical operational systems and to demonstrate the applicability of the proposed planning framework.

We evaluate the event–based ADP framework using a precomputed travel matrix. A maneuver matrix is generated offline for the selected satellites, providing three travel modes (low/med/high fuel) for each satellite pair $(i,j)$, each mode with a fixed time and a required change in velocity.
\subsection{Parameters used in the simulation}
The servicing vehicle is modeled as a chemical-propulsion spacecraft. The parameters used in the simulations are summarized in Table~\ref{tab:model_params_meo_geo_updated}. Values are obtained from prior studies where available, while remaining parameters are assumed based on typical servicing mission characteristics. The nominal degradation rate was selected as \(\theta=0.002~\mathrm{day}^{-1}\). As a reference for the characteristic frequency of servicing demand, the service-occurrence intervals reported by \citet{sarton2021framework} were converted to equivalent occurrence rates. Summing the rates associated with inspection, refueling, station keeping, repositioning, retirement, repair, and mechanism deployment gives an aggregate service-demand intensity of approximately \(2.06\times10^{-3}~\mathrm{day}^{-1}\). We therefore adopt \(0.002~\mathrm{day}^{-1}\) as a representative nominal degradation rate. Sensitivity to the degradation assumption is therefore evaluated using $\theta=0.002$, $0.003$, and $0.004~\mathrm{day}^{-1}$, together with heterogeneous satellite rates. Based on the cost of servicing a vehicle, fuel capacity, and an assumed operational lifetime of the servicing vehicle (1000 days), the fuel cost coefficient  $c_{\text{travel}}$, and the depreciation cost $c_{\text{d}}$ are calculated using the relationship given in section \ref{sec:cost_func}. The same values are considered in the study for MEO and GEO for costs and rewards to discuss the effect of orbital transfers on policy behaviors in MEO  and GEO. Hence, 2, 4, and 6 days are considered for orbital transfers in MEO for phasing, and 3, 6, and 8 days are considered in GEO for phasing, respectively (derived according to the description given in Section \ref{sec:orb_dynamics}). The orbital elements for the satellites in MEO and GEO are given in the appendix, Section \ref{appendix}.
 The learning curves of values and rewards presented in Section \ref{sec:7} show the estimated value of the canonical initial post-decision state (all satellites healthy, servicer at location 0, maximum fuel level). The simulator retains continuous propellant. The approximate value function uses 25 kg fuel bins at its finest aggregation level and broader groupings at coarser levels.
The training budget of 250 complete episodes is considered per seed. The exploration rate ($\epsilon$) is set to 0.05 at the beginning of training, with a linear decay to zero by 25 episodes. The final evaluation considered 50 rollouts per seed, giving 150 total rollouts per case with  ($\epsilon$) set to $0$.

All computations were performed using Python 3.9.19 on an Intel Core i7-1165G7 processor at 2.80 GHz with 32 GB RAM. Training one nine-satellite three-mode policy required approximately \(0.86\) h per seed for the limited-fuel cases and \(1.06\)-\(1.28\) h per seed for the unlimited-fuel cases. For the reduced three-satellite benchmark, exact DP required \(0.18\) min, while the matched ADP policy required approximately \(30\) min per seed. Training the 8-, 12-, and 15-satellite cases required \(0.68\), \(1.62\), and \(3.12\) h per seed, respectively. The three seeds were executed concurrently, so the total elapsed time for each case was approximately equal to the longest individual seed time.

\begin{table}[htbp]
\centering
\caption{Model parameters used for representative circular MEO and GEO servicing scenarios.}
\label{tab:model_params_meo_geo_updated}
\begin{tabular}{lcc}
\toprule
\textbf{Parameter} & \textbf{MEO} & \textbf{GEO} \\
\midrule
Discount factor per day $\gamma$ & \multicolumn{2}{c}{0.999739} \\
Continuous discount rate $\beta$ (day$^{-1}$)
& \multicolumn{2}{c}{$2.61\times10^{-4}$} \\
Satellite dry mass (kg) \cite{sarton2021framework} & \multicolumn{2}{c}{2000}  \\
Initial onboard fuel (kg) \cite{sarton2021framework} & \multicolumn{2}{c}{1000} \\
Specific impulse $I_{\mathrm{sp}}$ (s) \cite{sarton2021framework} & \multicolumn{2}{c}{400} \\
Orbital transfer time (days) & 2,4,6 & 3,6,8\\
Cost of servicing vehicle $C_{\text{sv}}$ (\$M) \cite{sarton2021framework} & \multicolumn{2}{c}{50} \\
Cost of downtime per day $c_{\text{down}}$ (\$M) \cite{sarton2021framework} & \multicolumn{2}{c} {0.1}\\
Depreciation cost per day $c_{\text{d}}$ (\$M) & \multicolumn{2}{c}{0.05}\\
Preventive maintenance revenue $r_{\textbf{PM}}$ (\$M) & \multicolumn{2}{c}{30} \\
Corrective maintenance revenue $r_{\textbf{CM}}$ (\$M) & \multicolumn{2}{c}{30} \\
Allowable service window $T_w$ (days) & \multicolumn{2}{c}  1\\
Cost of preventive maintenance $c_{\text{PM}}$ (\$M) \cite{sarton2021framework} & \multicolumn{2}{c}{0.2}\\
Cost of corrective maintenance $c_{\textbf{CM}}$ (\$M) \cite{sarton2021framework} & \multicolumn{2}{c}{0.4}\\
Delay penalty $c_{\text{penalty}}$ (\$M/day) \cite{sarton2021framework} & \multicolumn{2}{c}{0.2} \\
PM-delay weight $\kappa_{\text{PM}}$ & \multicolumn{2}{c}{0.3} \\
Preventive maintenance duration $\Delta t_{\text{PM}}$ (days) \cite{sarton2021framework} & \multicolumn{2}{c}{20} \\
Corrective maintenance duration $\Delta t_{\text{CM}}$ (days) \cite{sarton2021framework} & \multicolumn{2}{c}{30} \\
Idle duration $\Delta t_{\text{idle}}$ (days) & \multicolumn{2}{c}{1} \\
Fuel cost coefficient\ $c_{\text{travel}}$ (\$M/Kg) & \multicolumn{2}{c}{0.05} \\
Degradation rate $\theta_{01}$ \cite{sarton2021framework} & \multicolumn{2}{c}{0.002}\\
Degradation rate $\theta_{12}$ \cite{sarton2021framework} & \multicolumn{2}{c}{0.002}\\
\bottomrule
\end{tabular}
\end{table}

\section{Results}\label{sec:7}
This section presents key results evaluating the event–based SMDP framework under stochastic demand across fuel assumptions, maneuver models, and orbital regimes. ADP training with reward simulations is initially discussed, and the results are presented across MEO and GEO cases using a precomputed travel matrix under limited fuel. The training and analysis of the rollout trajectory for the limited-fuel case in MEO are presented in Section \ref{sec:meo_results}, and for GEO in Section \ref{sec:geo_results}. Later, training of MEO and GEO cases under infinite-fuel conditions and comparisons with finite-fuel cases are presented in Section \ref{sec:comparison}. Finally, a maintenance–oriented planning summary reporting the number and types of actions for the same case studies is also used to compare the policies in MEO and GEO and is discussed in Section \ref{sec:comparison}. Later, the performance of the MEO and GEO limited-fuel policies is presented in Section \ref{sec:meo_geo_policies}. Sensitivity analysis (sec. \ref{sec:sensitivity_analysis}), comparison with DP and baseline models (sec. \ref{sec:alg_comparison}), and the convergence behavior with increasing satellite number (sec. \ref{sec:convergence}) are presented in the respective sections.

\subsection{Circular orbit case study: MEO}\label{sec:meo_results}
This section presents the results for the circular-orbit MEO case study. The analysis is organized into three parts. First, the training behavior of the ADP algorithm is examined through the evolution of the initial post-decision state convergence and the rollout reward during learning. Second, a representative rollout trajectory is analyzed to illustrate the operational behavior of the learned servicing policy. Third, the reward components and the distribution of selected actions are examined to interpret the policy decisions in terms of service benefit, transfer cost, maintenance cost, depreciation, delay, and downtime. All reward components are evaluated directly in millions of dollars (\$M) and combined to obtain the total event reward, with service benefits entering as positive terms and costs and penalties as negative terms.

\begin{figure}[h!]
    \centering    \includegraphics[width=\linewidth]{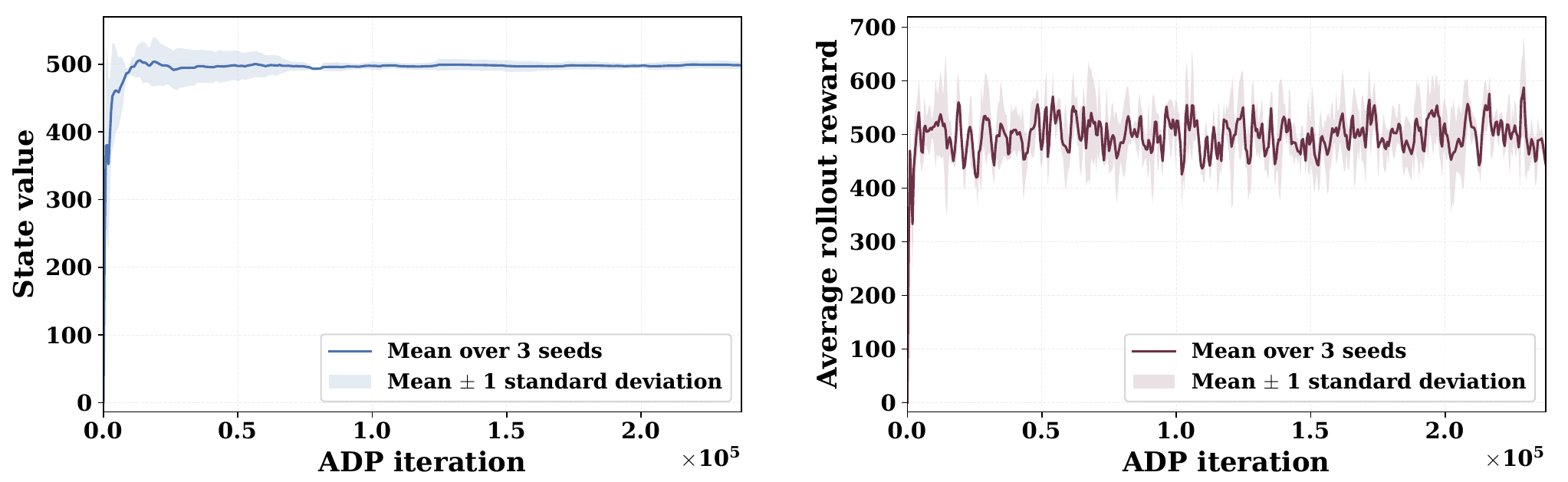}
    \caption{MEO training convergence with seed variability. The solid line represents the mean over independent seeds, and the shaded region represents one standard deviation.}
 \label{fig:meo_seed_variance_training}
\end{figure}

The initial post-decision state value represents the learned discounted expected future reward starting from a canonical state where all satellites are healthy with the learned policy followed thereafter. Its evolution across iterations reflects the ADP algorithm's convergence. In contrast, the average reward is an empirical performance measure obtained from Monte Carlo rollouts under the current policy. In Fig. \ref{fig:meo_seed_variance_training}, we report training results for the nine satellite MEO cases with limited servicing/fuel capacity. It shows the evolution of the estimated initial post-decision state value over ADP iterations, and its stabilization indicates that the value approximation has converged. The average reward per iteration is computed from simulated trajectories under the current policy, reflecting its operational performance during training. The training results are reported over 3 independent random seeds to show the variability of the learning process. The learned initial value agrees with the mean discounted return of \$485.20M to within 3\%. The variability in the estimated initial value is largest during early training and converges to a stable value. In contrast, the mean rollout reward continues to fluctuate around this value, reflecting a wider spread that captures the stochastic degradation and service-demand trajectories observed during training. The stabilization of the value and rewards over iterations suggests that the learned servicing policy is stable under the considered MEO configuration.

\begin{figure}[h!]
    \centering
    \includegraphics[width=1\linewidth]{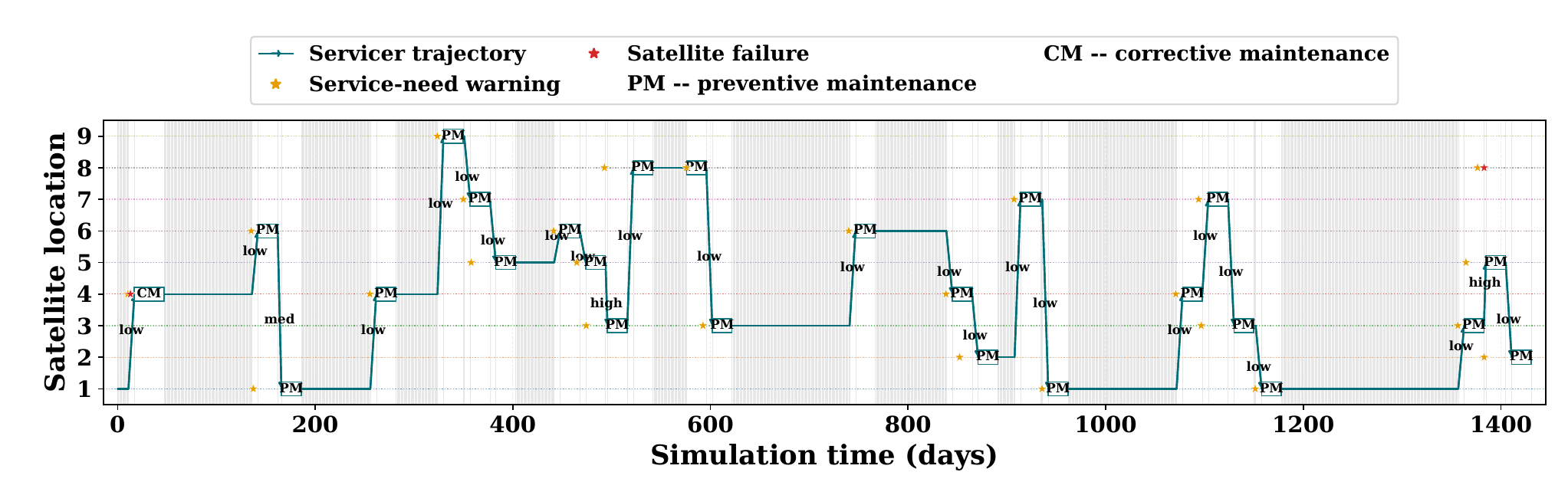}
    \caption{Rollout trajectory simulation of servicing policy in MEO under limited fuel}
    \label{fig:rollout_traj_meo}
\end{figure}
\begin{figure}
    \centering
\includegraphics[width=0.9\linewidth]{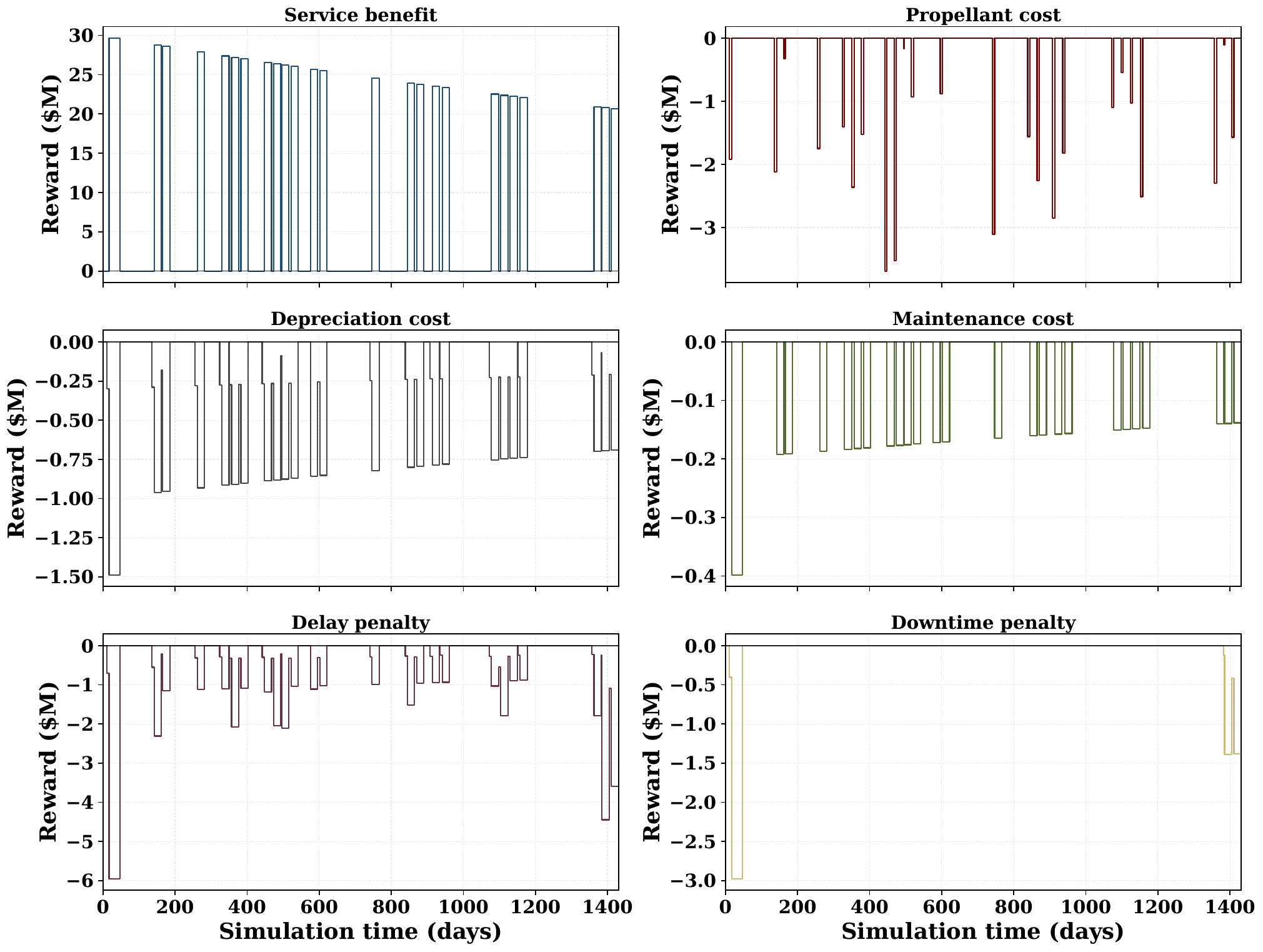}
    \caption{Reward components over the time horizon for the rollout trajectory shown in Figure \ref{fig:rollout_traj_meo}}
    \label{fig:reward_components_meo}
\end{figure}

Figure~\ref{fig:rollout_traj_meo} presents a representative MEO mission lasting approximately 1431 days before operational fuel exhaustion. The vertical axis represents the satellite location, while the horizontal axis represents simulation time. The trajectory of the servicing vehicle shows how it moves between satellites in response to service demands. The warning markers indicate the occurrence of preventive-maintenance demand, while the service labels indicate the actions selected by the policy.

The rollout contains 26 generated maintenance demands, of which 25 are completed before termination. These comprise 24 PM actions and one CM action. The first demand progresses to failure early in the mission and is subsequently resolved by a CM. A second failure occurs late in the rollout and remains outstanding when the mission terminates. Thus, most demands are serviced preventively. The servicer performs 24 transfers: 21 low-mode, one medium-mode, and two high-mode maneuvers. All transfers are associated with an outstanding maintenance demand, and no repositioning maneuver to a healthy satellite occurs. One PM action is performed directly at the servicer's current location, while the remaining services are preceded by transfer to the target satellite. This indicates the sequential planning of the servicing vehicle. Once a demand appears, the SV selects a transfer mode, reaches the target satellite, and then performs maintenance.

Figure \ref{fig:reward_components_meo} decomposes the discounted reward obtained during the representative MEO rollout into its components. The service benefit appears as positive spikes at times when maintenance is completed, whereas propellant, depreciation, maintenance, delay, and downtime costs appear as negative contributions. Since each reward component is stated in present-value terms with respect to the start of the rollout, contributions that occur later typically have smaller absolute magnitudes than the same contributions occurring earlier. However, the size of the spikes is not determined by discounting alone. Propellant expenses also vary with the chosen transfer mode and satellite pair, whereas depreciation, delay, and downtime costs are determined by the corresponding event lengths and the state of the system.

The delay penalty begins once an outstanding maintenance demand exceeds the allowable service window of $T_w=1$ day. It accrues continuously over the durations of travel, maintenance, and waiting events during which the demand is overdue, with PM demands penalized at the reduced factor $\kappa_{\mathrm{PM}}$ and failed satellites penalized at the full rate. The downtime component is nonzero in this rollout as two demands progress to failure. The first failure occurs early in the mission and is subsequently resolved by CM, whereas the second occurs near the end and remains unresolved at operational fuel exhaustion. This terminal outstanding failure therefore contributes to both the delay and downtime penalties near the end of the rollout.

Overall, the reward decomposition is consistent with a predominantly preventive strategy and most transfers use the low-propellant mode. The action distribution over multiple rollouts is reported in Table~\ref{tab:action_count_summary}.

\subsection{Circular orbit case study: GEO}\label{sec:geo_results}
\begin{figure}[h!]
    \centering
\includegraphics[width=\linewidth]{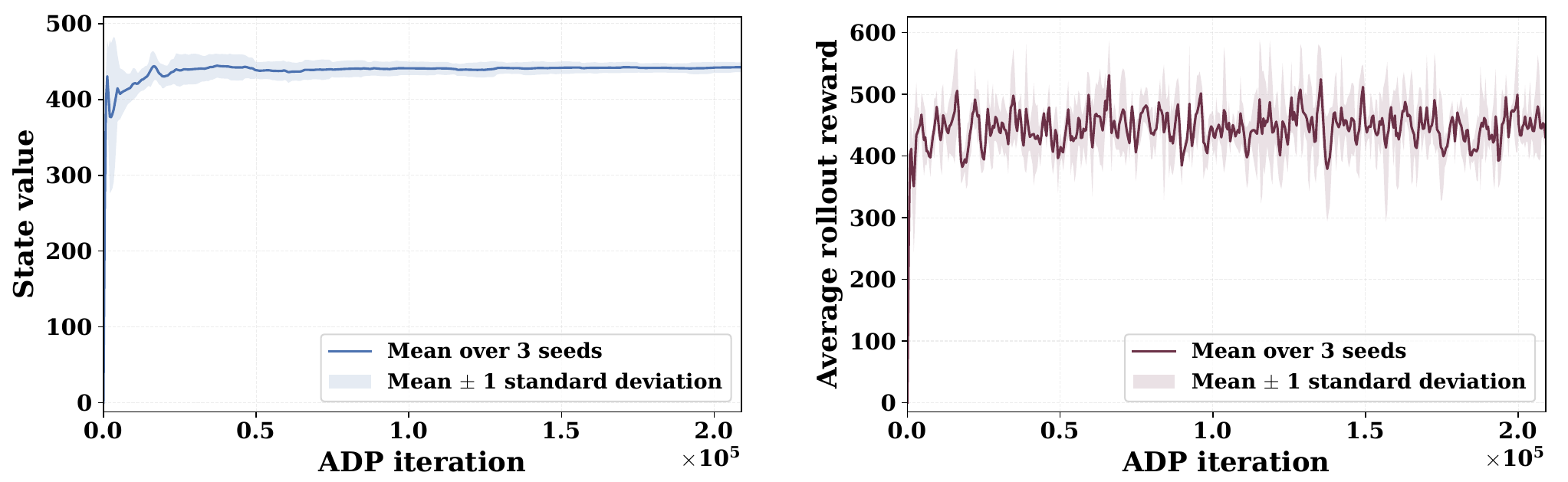}
    \caption{GEO training convergence with seed variability. The solid line represents the mean over independent seeds, and the shaded region represents one standard deviation.}
    \label{fig:geo_seed_variance_training}
\end{figure}
\begin{figure}[h!]
    \centering
    \includegraphics[width=1\linewidth]{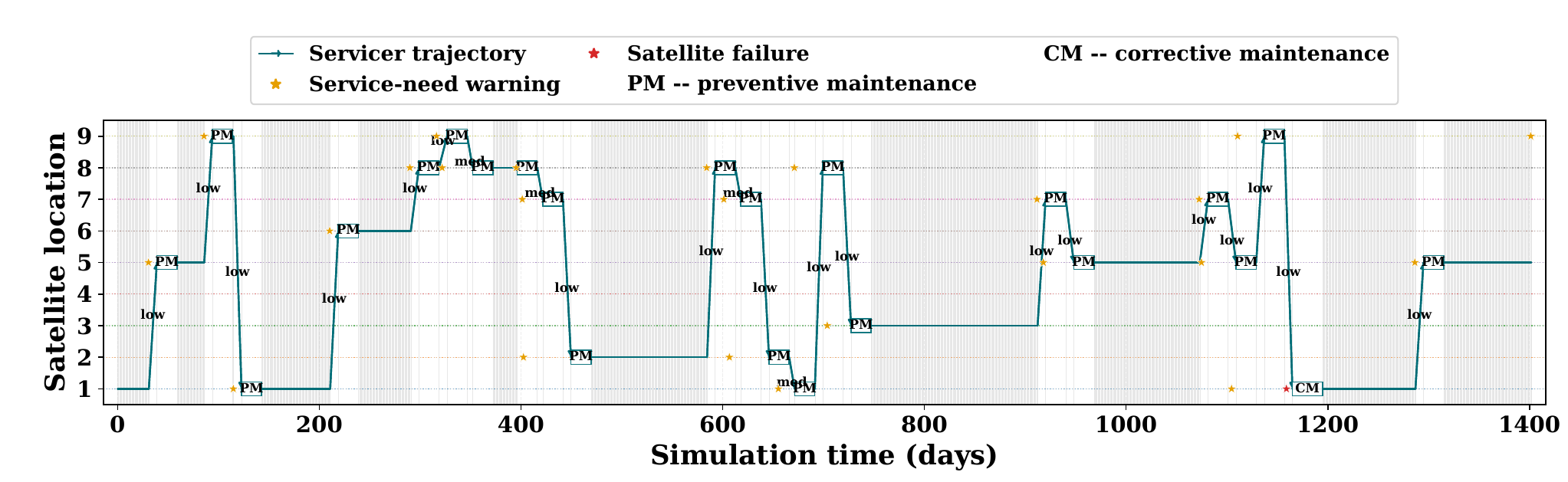}
    \caption{Rollout trajectory simulation of servicing policy in GEO under limited fuel}
    \label{fig:rollout_traj_geo}
\end{figure}
\begin{figure}
    \centering
    \includegraphics[width=0.9\linewidth]{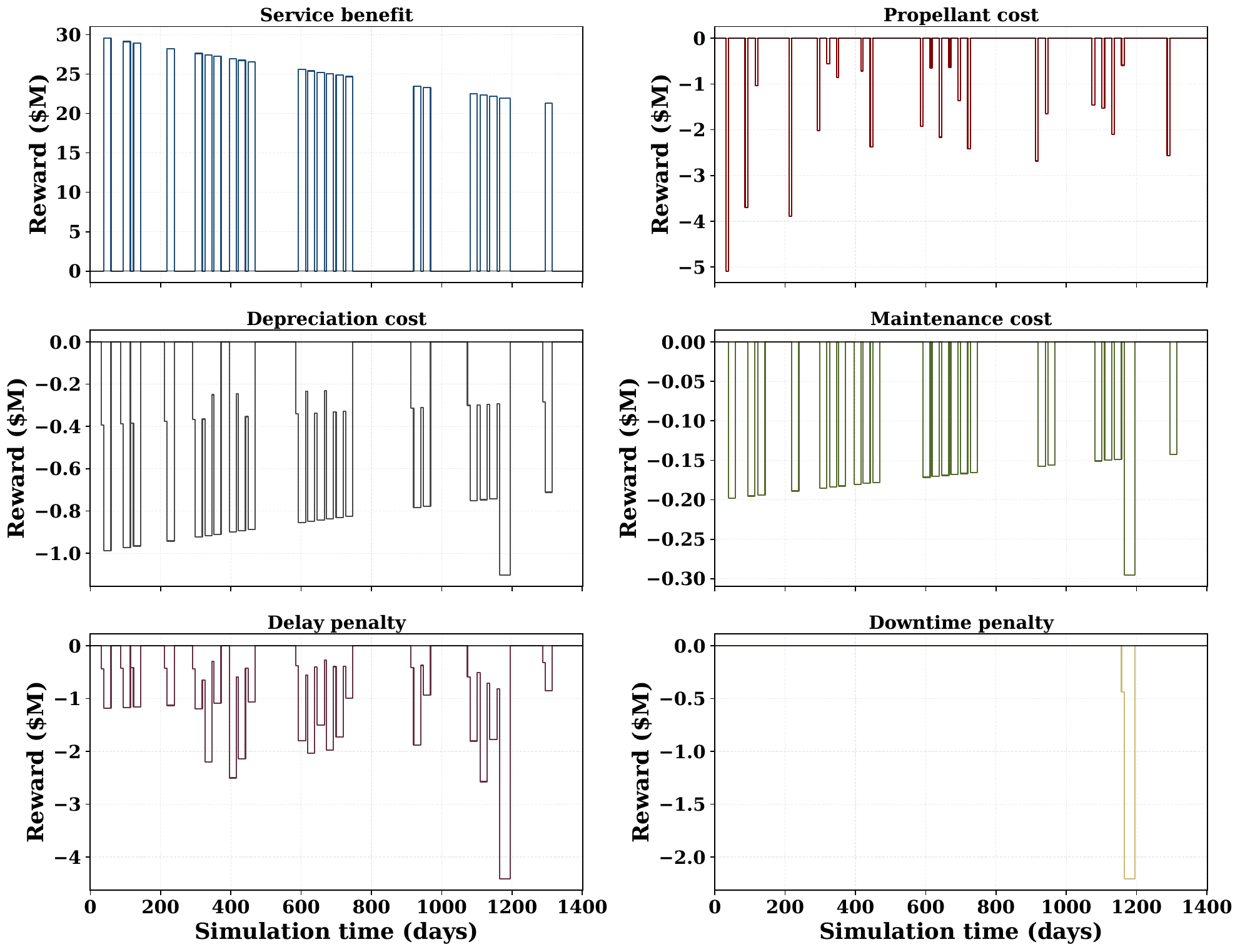}
    \caption{Reward components over the time horizon for the rollout trajectory shown in Figure \ref{fig:rollout_traj_geo}}
    \label{fig:geo_reward_components}
\end{figure}

The GEO case study is analyzed using the same performance indicators as the MEO case: training convergence, a representative rollout trajectory, reward-component decomposition, and action-counts statistics over multiple rollouts. The specific behavior observed for the GEO configuration is discussed.

Figure \ref{fig:geo_seed_variance_training} presents the training convergence for the GEO case study over 3 independent random seeds. It depicts the evolution of the learned initial post-decision state value and the average rollout reward obtained under the current policy during training. The state value increases rapidly during the initial phase of training and then stabilizes, indicating convergence. The shaded region indicates the variability across random seeds, as expected, since satellite degradation events are stochastic and different training runs encounter different demand sequences. The learned initial value agrees with the mean discounted return of \$449.42M to within 2\%.

The representative GEO trajectory in Fig.~\ref{fig:rollout_traj_geo} lasts approximately 1402 days. During this rollout, 24 maintenance demands are generated, of which 23 are completed before operational fuel exhaustion. The completed services comprise 22 PM actions and one CM action. Thus, most demands are met before failure occurs. One demand reaches the failed state and is subsequently resolved by CM, while a final PM demand generated shortly before termination remains outstanding.

The SV performs 22 transfers: 18 use the low-propellant mode, and four use the medium mode, while no high-mode transfer is selected. Every transfer is directed toward an outstanding maintenance demand; no repositioning maneuver to a healthy satellite occurs in this rollout. One PM action is performed directly at the SV's current location and therefore does not require a preceding transfer. The predominance of the low mode indicates that the policy generally conserves propellant, whereas the selective use of the medium mode shows that it occasionally accepts greater propellant expenditure to reduce transfer time.

Figure~\ref{fig:geo_reward_components} decomposes the discounted reward obtained during the same representative GEO rollout. Its overall structure is similar to that observed for MEO. The propellant cost appears as a negative spike for each transfer and is generally larger in magnitude than in the MEO rollout because GEO transfers require greater propellant expenditure. The magnitude of each spike also depends on the selected transfer mode and maneuver requirements. Consistent with the trajectory, the rollout contains 18 low-mode and four medium-mode transfers, with no high-mode or repositioning maneuvers. Maintenance costs occur when PM or CM is completed, with the single CM action producing a distinct corrective-maintenance cost near the end of the mission. The magnitudes of corresponding reward and cost spikes generally decrease over time because all components are discounted to the beginning of the rollout. The final outstanding demand does not produce a visible delay penalty because it arises only approximately $0.57$ days before termination and therefore remains within the one-day tolerance window. A quantitative comparison of the action distribution over multiple rollouts for the GEO case study is also provided later in Table~\ref{tab:action_count_summary}.

\subsection{Comparative study based on fuel availability and orbital regimes}\label{sec:comparison}
This section compares the learned servicing policies across fuel assumptions and orbital regimes. The comparison is based on the average action count distribution across 150 rollout simulations for each case. Limited-fuel rollouts terminate at operational fuel exhaustion, whereas each unlimited-fuel case is evaluated over a fixed horizon equal to the mean operational lifetime of its corresponding limited-fuel case. The MEO and
GEO unlimited fuel horizons are set to the corresponding mean limited-fuel operational
lifetimes, 1462.29 and 1417.10 days, respectively. Policy behavior is therefore summarized using both the average number of actions per rollout and the percentage distribution of action types.
\begin{table}[h!]
\centering
\caption{Summary of average action-count distribution for MEO and GEO servicing policies over 150 rollouts in each case. Percentages are computed with respect to the total average number of actions per rollout in each case.}
\label{tab:action_count_summary}
\resizebox{\linewidth}{!}{%
\begin{tabular}{lrrrrrrrr}
\toprule
& \multicolumn{4}{c}{MEO} & \multicolumn{4}{c}{GEO} \\
\cmidrule(lr){2-5}\cmidrule(lr){6-9}
& \multicolumn{2}{c}{Limited fuel}
& \multicolumn{2}{c}{Unlimited fuel}
& \multicolumn{2}{c}{Limited fuel}
& \multicolumn{2}{c}{Unlimited fuel} \\
Action sequence
& Count & Percentage
& Count & Percentage
& Count & Percentage
& Count & Percentage \\
\midrule
Travel + PM Low
& 20.45 & 81.62\%
& 20.50 & 71.43\%
& 18.92 & 79.83\%
& 20.49 & 86.27\% \\

Travel + PM Med
& 1.32 & 5.27\%
& 0.57 & 2.00\%
& 1.35 & 5.71\%
& 0.58 & 2.44\% \\

Travel + PM High
& 0.71 & 2.85\%
& 0.70 & 2.44\%
& 0.05 & 0.23\%
& 0.03 & 0.14\% \\

Travel + CM Low
& 0.40 & 1.60\%
& 0.47 & 1.65\%
& 0.49 & 2.05\%
& 0.60 & 2.53\% \\

Travel + CM Med
& 0.13 & 0.53\%
& 0.07 & 0.23\%
& 0.16 & 0.68\%
& 0.14 & 0.59\% \\

Travel + CM High
& 0.07 & 0.29\%
& 0.04 & 0.14\%
& 0.02 & 0.08\%
& 0.04 & 0.17\% \\

Positioning
& 0.55 & 2.21\%
& 4.75 & 16.56\%
& 0.98 & 4.14\%
& 0.36 & 1.52\% \\

Standalone PM
& 1.41 & 5.64\%
& 1.59 & 5.55\%
& 1.73 & 7.29\%
& 1.51 & 6.34\% \\

Standalone CM
& 0.00 & 0.00\%
& 0.00 & 0.00\%
& 0.00 & 0.00\%
& 0.00 & 0.00\% \\
\midrule

Total average active sequences
& 25.06 & 100.00\%
& 28.70 & 100.00\%
& 23.70 & 100.00\%
& 23.75 & 100.00\% \\
\bottomrule
\end{tabular}%
}
\end{table}

Table~\ref{tab:action_count_summary} reports the action sequences followed in different cases. The sequence of actions prescribed by the learned policy is recorded, and the frequency of each action is counted over the simulation horizon or until the SV exhausts its available fuel. A Travel~+~PM or Travel~+~CM entry denotes a transfer to a satellite with an outstanding demand followed by the corresponding service.  Positioning denotes travel to a healthy satellite without an outstanding demand, and a standalone service is performed when the servicer is already at the target. The policies reflect the sequential nature of the servicing missions. Most of the time, the servicing vehicle travels to the target just before performing maintenance. The amount of fuel and the time are optimally determined in advance based on the servicing demand, urgency, and time under degradation.

\subsubsection{Effect of fuel availability}
\begin{figure}[h!]
    \centering
\includegraphics[width=0.95\linewidth]{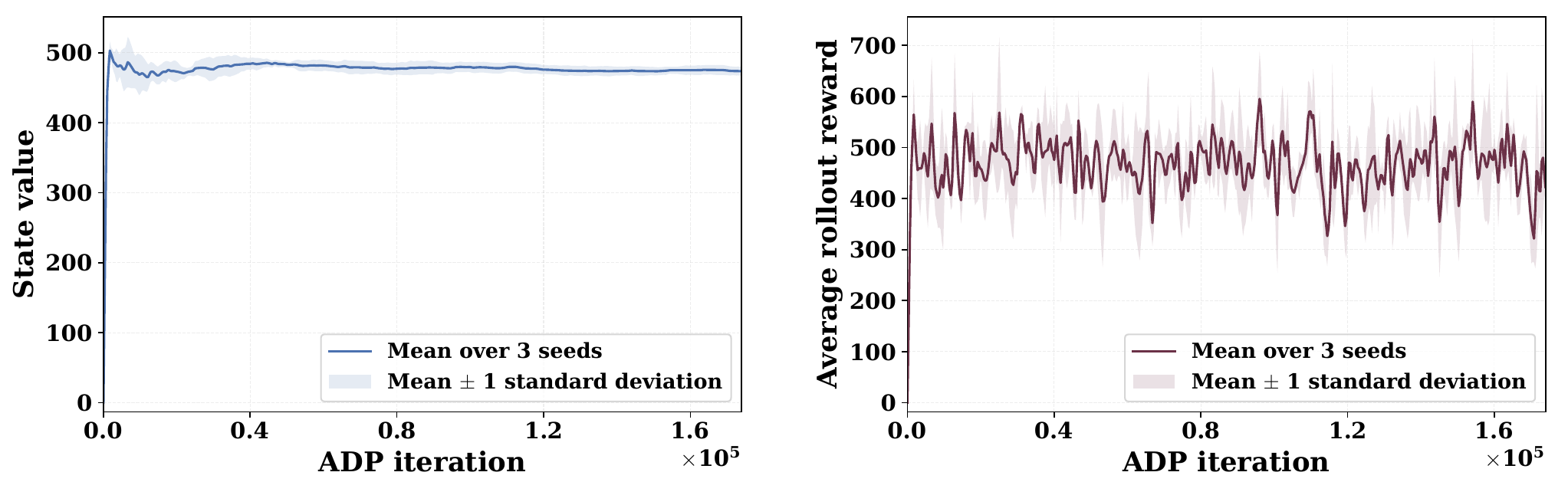}
    \caption{MEO training convergence with seed variability. The solid line represents the mean over independent seeds, and the shaded region represents one standard deviation.}
    \label{fig:meo_combined_unlimited_fuel}
\end{figure}

\begin{figure}[h!]
    \centering
    \includegraphics[width=0.95\linewidth]{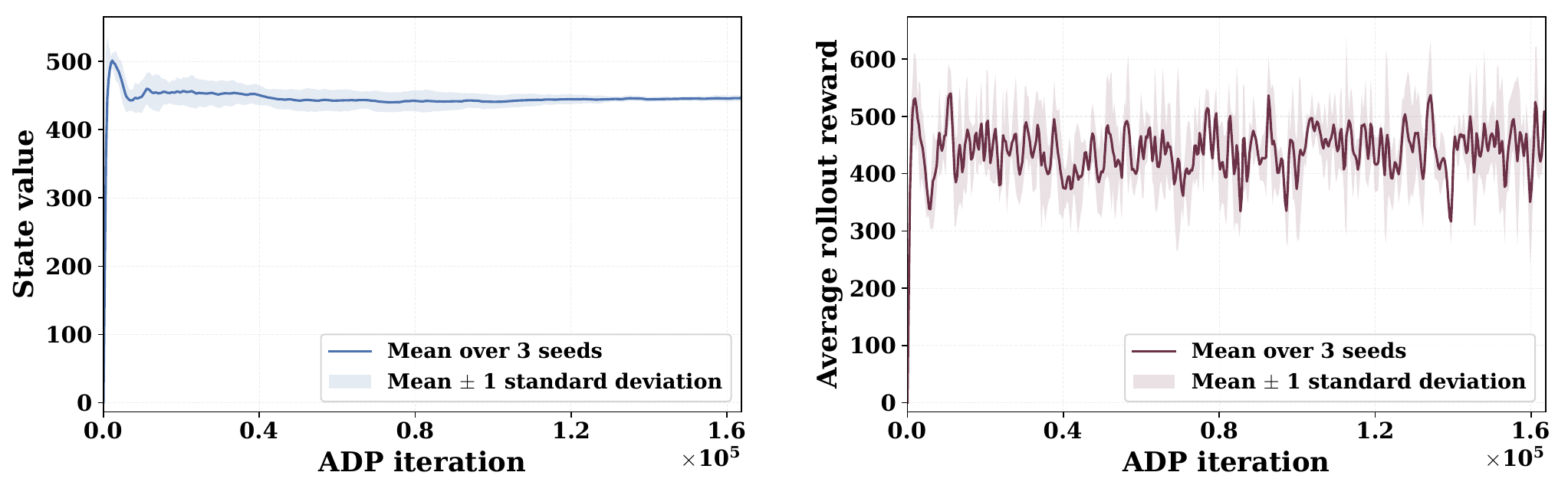}
    \caption{GEO training convergence with seed variability. The solid line represents the mean over independent seeds, and the shaded region represents one standard deviation.}
    \label{fig:geo_combined_unlimited_fuel}
\end{figure}

  The Figures \ref{fig:meo_combined_unlimited_fuel} and \ref{fig:geo_combined_unlimited_fuel} are the value convergence and reward convergence plots for MEO and GEO under the assumption of infinite fuel availability. Fuel is excluded from the state representation in this case, so propellant availability does not constrain the policy.

In MEO, removing the finite-fuel constraint noticeably changes the distribution of active sequences. Their mean number increases from 25.1 to 28.7 per rollout. This increase is driven by positioning, which rises from 0.6 to 4.8 sequences and from 2.2\% to 16.6\% of recorded action sequences. In contrast, low-mode Travel + PM remains unchanged at 20.5 sequences per rollout. Therefore, the additional activity does not indicate a proportional increase in completed maintenance; instead, it primarily reflects more frequent travel to satellites with no pending demands.

Removing the finite-propellant constraint reduces the future resource impact of positioning. Extra transfers no longer risk depleting fuel needed for later service demands, though immediate propellant and time costs still matter. Shorter transfer durations can also reduce the time cost of repositioning, which is consistent with the more frequent repositioning in unlimited-fuel MEO.

In GEO, the total mean number of active sequences remains approximately unchanged at 23.7 under both fuel assumptions. Positioning decreases from 1.0 to 0.4 sequences per rollout, while low-mode Travel + PM increases from 18.9 to 20.5. The corresponding shares change from 4.1\% to 1.5\% for positioning and from 79.8\% to 86.3\% for low-mode Travel + PM. Thus, removing the fuel constraint shifts the GEO sequence distribution toward demand-driven preventive servicing without increasing overall activity.

The difference in positioning patterns aligns with the distinct transfer settings examined here. For longer GEO transfers, additional repositioning becomes less appealing because it incurs time-related penalties and delays the next servicing choice, even when propellant is not a limiting factor. When fuel is constrained, repositioning is still relatively rare in both cases.

Across all four cases, low-mode Travel + PM remains the dominant sequence, accounting for 71.4–86.3\%. The combined share of medium- and high-mode preventive transfers decreases from 8.1\% to 4.4\% in MEO and from 5.9\% to 2.6\% in GEO when the fuel constraint is removed. CM sequences remain uncommon, and standalone CM is not observed. Consequently, the main policy structure remains predominantly preventive and reliant on low-propellant transfers; removing the fuel constraint does not automatically result in greater use of faster transfer modes. The unlimited-fuel case is used to study changes in the structure of the policy.
\subsubsection{Comparison of limited-fuel performance in MEO and GEO
}\label{sec:meo_geo_policies}

 The service rewards and costs are kept the same across both orbital regimes, while transit times and fuel consumption vary between MEO and GEO. The reward curves for both MEO and GEO converge to different levels. The MEO scenario achieves a higher converged reward than the GEO case under the same reward and cost assumptions. This difference, therefore, reflects the effect of the orbital transfer environment, particularly the differences in transfer duration and propellant consumption between the two orbital regimes. In GEO, the orbital times are longer and more expensive when compared to MEO. This leads to higher value convergence in MEO.

The three-mode ADP policy is evaluated for nine-satellite MEO and GEO constellations, with both degradation transition rates set to 0.002 per day. Each orbital regime is evaluated using three independently trained policies, with 50 held-out rollouts per policy, for a total of 150 rollouts per regime. Limited-fuel evaluation continues until operational fuel exhaustion, using the same termination rule in both cases. The performance table reports the mean and sample standard deviation across the three policy-level means.

\begin{figure}[h!]
    \centering
\includegraphics[width=0.8\linewidth]{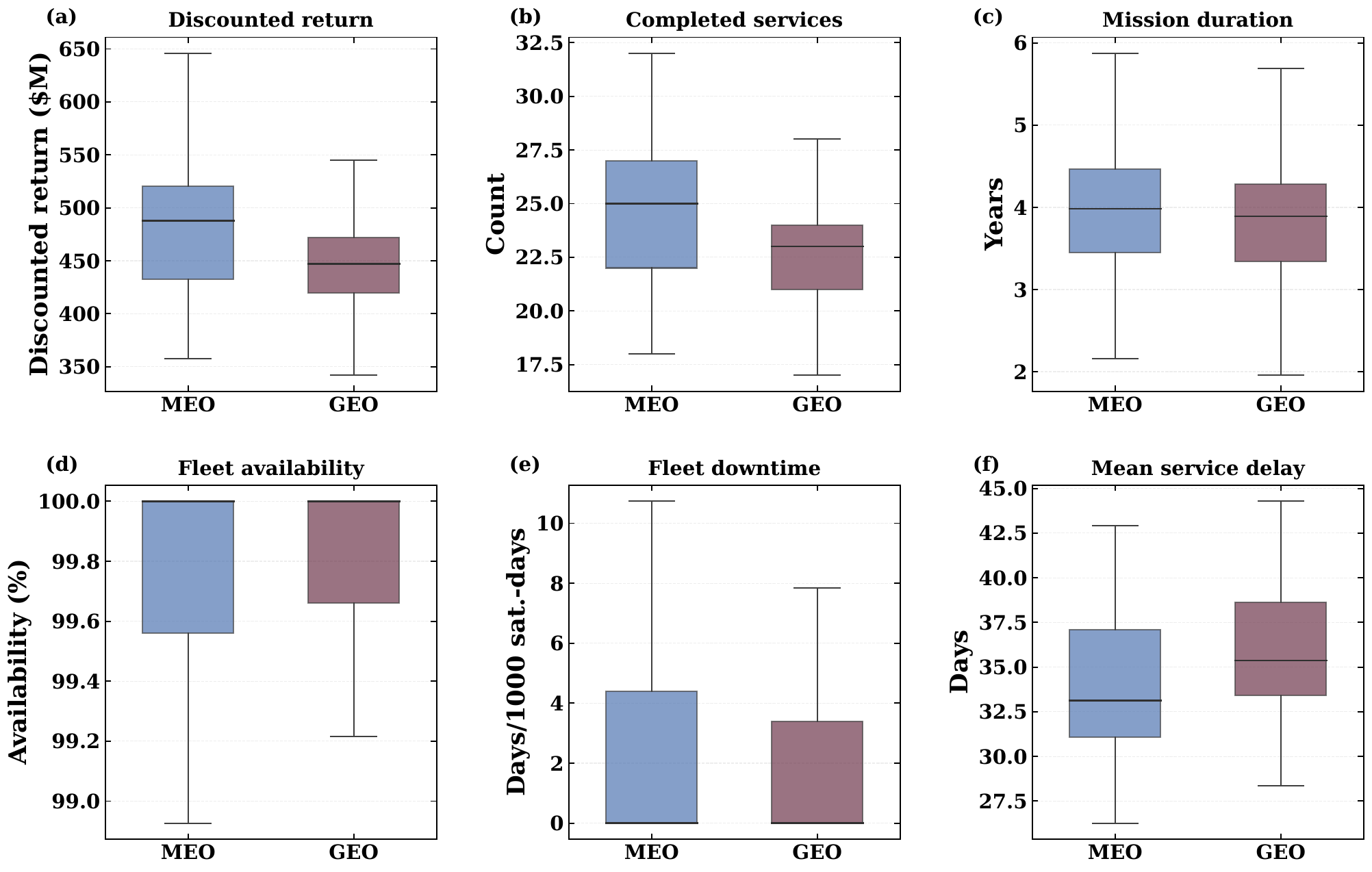}
    \caption{Limited-fuel performance of the three-mode ADP policy in MEO and GEO at $\theta_{01}=\theta_{12}=0.002\;\mathrm{day}^{-1}$. Each distribution contains 150 operational-fuel-exhaustion rollouts. Boxes summarize the distribution across stochastic rollouts.}
    \label{fig:meo_geo_limited_performance}
\end{figure}

To enable comparison across rollouts with different mission durations, fleet downtime is normalized by the total satellite operating time. One satellite day corresponds to one satellite observed for one day. The normalized downtime is therefore reported as the cumulative number of days spent in the failed state across all satellites per 1000 satellite-days of operation. Figure~\ref{fig:meo_geo_limited_performance} compares the performance metrics between MEO and GEO based on the rollout simulations. The corresponding numerical results are reported in Table~\ref{tab:meo_geo_theta002_performance}. In the table, the mean and the standard deviation across the three policy-level means are presented.

\begin{table}[t]
\centering
\caption{Limited-fuel performance at
$\theta_{01}=\theta_{12}=0.002\,\mathrm{day}^{-1}$. Values are mean $\pm$
sample standard deviation across three independently trained policy-level
means, with 50 held-out rollouts per policy.}
\label{tab:meo_geo_theta002_performance}
\resizebox{\linewidth}{!}{%
\begin{tabular}{lcc}
\toprule
Metric & MEO & GEO \\
\midrule
Discounted return (\$M) & $485.20\pm7.33$ & $449.42\pm3.08$ \\
Operational lifetime (days) & $1462.3\pm25.4$ & $1417.1\pm8.5$ \\
Propellant consumed (kg) & $979.6\pm1.2$ & $978.6\pm3.9$ \\
Completed services & $24.51\pm0.40$ & $22.72\pm0.16$ \\
Availability (\%) & $99.759\pm0.001$ & $99.763\pm0.008$ \\
Downtime (days per 1000 satellite-days) & $2.41\pm0.01$ & $2.37\pm0.08$ \\
Mean service delay (days) & $33.99\pm0.04$ & $36.35\pm0.06$ \\
Satellite failures & $0.653\pm0.012$ & $0.667\pm0.023$ \\
Demand completion (\%) & $95.92\pm0.11$ & $95.57\pm0.06$ \\
\bottomrule
\end{tabular}%
}
\end{table}

The main advantages of the MEO case are the number of completed services, response time, and discounted return rather than fleet availability. The mean operational lifetime is 1462.3 days in MEO and 1417.1 days in GEO, approximately 3.2\% longer in MEO. Over this lifetime, the MEO policy completes an average of 24.51 services, compared with 22.72 in GEO, an increase of approximately 7.9\%. The mean service delay is also lower in MEO, at 33.99 days, compared with 36.35 days in GEO, representing a reduction of approximately 6.5\%.

The greater number of completed services is accompanied by a higher mean discounted return: 485.20 million dollars in MEO compared with 449.42 million dollars in GEO, an increase of approximately 8.0\%. Total propellant consumption before operational exhaustion is nearly identical, at 979.6 kg and 978.6 kg, respectively. The MEO policy therefore completes more services and operates for longer while using approximately the same total propellant.

These results are consistent with the shorter transfer durations and lower per-transfer propellant requirements described for the selected MEO scenario.

The reliability metrics are very similar between the two orbital regimes. Availability is 99.759\% in MEO and 99.763\% in GEO, while normalized downtime is 2.41 and 2.37 days per 1000 satellite-days, respectively. MEO has a slightly lower mean number of failure episodes (0.653 versus 0.667) and a slightly higher demand-completion fraction (95.92\% versus 95.57\%). Both regimes reach nearly the same reliability.

Taken together, the limited-fuel findings indicate that the chosen MEO setup enables a greater number of services to be completed, reduces service waiting times, extends mission lifetime, and yields a larger discounted return. Both orbital regimes achieve comparably high availability while using nearly the same total propellant.
\subsection{Sensitivity analysis with respect to degradation rate}\label{sec:sensitivity_analysis}
The degradation-rate sensitivity analysis used the nine-satellite limited-fuel MEO configuration as the reference case. The two transition rates were first
varied homogeneously as $\theta_{01}=\theta_{12}\in\{0.002,0.003,0.004\}\;\mathrm{day}^{-1}$. A heterogeneous constellation is considered in which, for each satellite
values of both $\theta_{01}$ and $\theta_{12}$ were assigned from the same set,
$\{0.002,0.003,0.004\}\;\mathrm{day}^{-1}$, with three occurrences of each
rate and a constellation mean of $0.003\;\mathrm{day}^{-1}$.
  All other model
parameters were unchanged. For each degradation-rate setting, three independently trained policies were each evaluated over 50 rollouts. Results are reported as the mean and sample standard deviation across the three seed means. Limited-fuel rollout durations vary because evaluation continues until the operational fuel is exhausted.
\begin{figure}[h!]
    \centering
    \includegraphics[width=\linewidth]{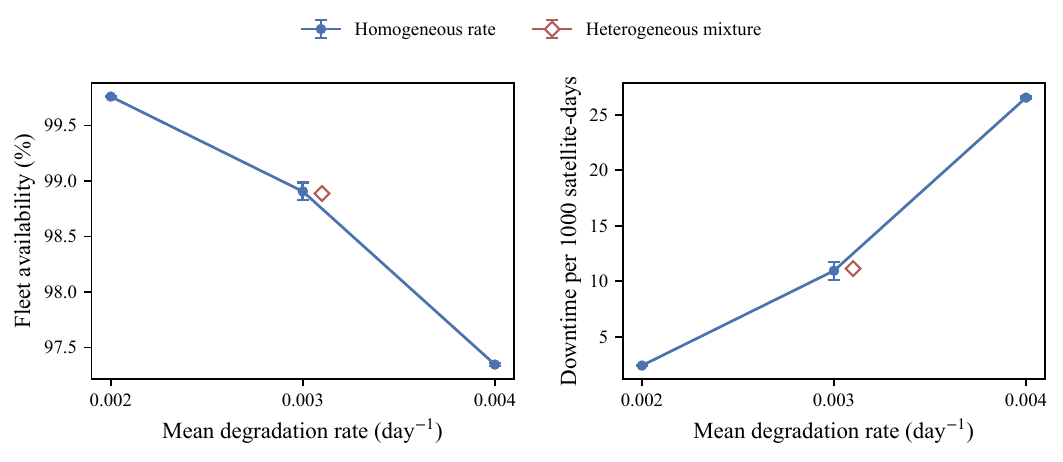}
\caption{Sensitivity of fleet availability and cumulative fleet downtime
    to the satellite degradation rate for the nine-satellite MEO limited-fuel
    case. }
\label{fig:degradation_rate_sensitivity}
\end{figure}

\begin{table}[H]
\centering
\caption{Degradation-rate sensitivity for the nine-satellite MEO limited-fuel
case. Values are mean $\pm$ sample standard deviation across three independently
trained policy-level means, with 50 rollouts per policy.}
\label{tab:degradation_sensitivity}
\resizebox{\linewidth}{!}{%
\begin{tabular}{lrrrrrrr}
\toprule
Degradation setting & Lifetime (days) & Return (\$M) & Availability (\%) & Downtime/1000 sat.-days & Delay (days) & Completion (\%) & Failures \\
\midrule
$0.002$ & $1462.3\pm25.4$ & $485.2\pm7.3$ & $99.759\pm0.001$ & $2.41\pm0.01$ & $33.99\pm0.04$ & $95.92\pm0.11$ & $0.65\pm0.01$ \\
$0.003$ & $1070.5\pm21.8$ & $508.2\pm10.3$ & $98.905\pm0.081$ & $10.95\pm0.81$ & $40.46\pm0.20$ & $95.58\pm0.10$ & $1.67\pm0.13$ \\
$0.004$ & $967.5\pm0.2$ & $518.0\pm0.4$ & $97.346\pm0.010$ & $26.54\pm0.10$ & $49.37\pm0.02$ & $95.05\pm0.12$ & $3.15\pm0.01$ \\
Heterogeneous mixture & $1121.0\pm24.0$ & $522.4\pm10.9$ & $98.886\pm0.005$ & $11.14\pm0.05$ & $40.72\pm0.15$ & $95.91\pm0.05$ & $1.73\pm0.04$ \\
\bottomrule
\end{tabular}%
}
\end{table}

Increasing the homogeneous degradation rate from 0.002 to
$0.004\,\mathrm{day}^{-1}$ reduces mean operational lifetime from 1462.3 to
967.5 days and availability from 99.759\% to 97.346\%.  Normalized downtime
increases from 2.41 to 26.54 days per 1000 satellite-days, mean service delay
increases from 33.99 to 49.37 days, and failure episodes increase from 0.65 to
3.15 per rollout.  Demand completion decreases more moderately, from 95.92\%
to 95.05\%.  At higher degradation rates, the demand on the single servicer grows, which lowers availability and shortens the operational lifetime.

Discounted return increases from \$485.2M to \$518.0M as the degradation rate
increases, despite the deterioration in operational metrics.  Higher degradation creates more service opportunities and, therefore, more positive service-benefit events. Availability, downtime, completion fraction, and failure count are
therefore more direct measures of operational robustness than total return
when the demand-generating process itself is varied.

The heterogeneous case is broadly comparable to the homogeneous 0.003 case,
as expected from their equal mean degradation rate, but the two are not
identical.  The heterogeneous constellation has a longer mean lifetime
(1121.0 versus 1070.5 days) and a higher return (\$522.4M versus \$508.2M),
while availability, normalized downtime, delay, and failure count are close.
This difference indicates that aggregate performance depends on the
distribution of degradation rates across satellites, not only on their mean.

\subsection{Comparison between DP, ADP, heuristics, and baseline models}\label{sec:alg_comparison}
The proposed three-transfer-mode ADP policy was compared with two alternatives: a retrained low-$\Delta v$ ADP baseline whose action space is
restricted to the low transfer mode, and a greedy nearest-demand heuristic. Each
policy is evaluated using 50 rollouts for each of 3 matched random seeds.
Because limited-fuel mission lengths differ, fleet downtime is reported per
1000 satellite-days in Table~\ref{tab:policy_comparison_consistent}. The nominal degradation rate used in the performance analysis is \(\theta_{01}=\theta_{12}=0.002~\mathrm{day}^{-1}\).
\begin{table}[H]
\centering
\caption{Comparison of the final three-mode ADP policies, limited-fuel
low-$\Delta v$ ADP baselines, and matched nearest-demand heuristics. ADP entries are mean $\pm$ sample standard
deviation across three independently trained policy-level means. Heuristic
entries are mean $\pm$ Monte Carlo standard error over 50 rollouts.}
\label{tab:policy_comparison_consistent}
\resizebox{\linewidth}{!}{%
\begin{tabular}{lllrrrrrr}
\toprule
Orbit & Fuel & Policy & Operational lifetime (days) & Return (\$M) & Availability (\%) & Downtime/1000 sat.-days & Delay (days) & Completion (\%) \\
\midrule
\multirow{3}{*}{MEO}
& \multirow{3}{*}{Limited} & Three-mode ADP & $1462.3\pm25.4$ & $485.2\pm7.3$ & $99.759\pm0.001$ & $2.41\pm0.01$ & $33.99\pm0.04$ & $95.92\pm0.11$ \\
& & Low-$\Delta v$ ADP & $1474.8\pm27.3$ & $482.7\pm10.4$ & $99.742\pm0.011$ & $2.58\pm0.11$ & $34.29\pm0.07$ & $95.93\pm0.13$ \\
& & Nearest-demand heuristic & $1483.6\pm46.9$ & $493.2\pm8.6$ & $99.760\pm0.042$ & $2.40\pm0.42$ & $34.11\pm0.58$ & $95.95\pm0.11$ \\
\midrule
\multirow{3}{*}{GEO}
& \multirow{3}{*}{Limited} & Three-mode ADP & $1417.1\pm8.5$ & $449.4\pm3.1$ & $99.763\pm0.008$ & $2.37\pm0.08$ & $36.35\pm0.06$ & $95.57\pm0.06$ \\
& & Low-$\Delta v$ ADP & $1452.0\pm2.3$ & $456.8\pm1.3$ & $99.761\pm0.018$ & $2.39\pm0.18$ & $36.46\pm0.08$ & $95.68\pm0.18$ \\
& & Nearest-demand heuristic & $1450.0\pm41.9$ & $458.3\pm6.9$ & $99.781\pm0.044$ & $2.19\pm0.44$ & $36.02\pm0.71$ & $95.67\pm0.16$ \\
\bottomrule
\end{tabular}%
}
\end{table}
\begin{table}[H]
\centering
\caption{Paired limited-fuel discounted-return differences.}
\label{tab:policy_return_differences}
\resizebox{\linewidth}{!}{%
\begin{tabular}{llrrrl}
\toprule
Orbital regime & Contrast & Difference (\$M) & Relative difference & 95\% CI (\$M) & $p$-value  \\
\midrule
\multirow{3}{*}{MEO}
& Three-mode ADP $-$ low-$\Delta v$ ADP & 2.47 & 0.51\% & $[-19.21,24.14]$ & 0.673  \\
& Three-mode ADP $-$ nearest-demand & -7.98 & -1.62\% & $[-26.20,10.24]$ & 0.200  \\
& Low-$\Delta v$ ADP $-$ nearest-demand & -10.44 & -2.12\% & $[-36.24,15.36]$ & 0.224  \\
\midrule
\multirow{3}{*}{GEO}
& Three-mode ADP $-$ low-$\Delta v$ ADP & -7.40 & -1.62\% & $[-18.13,3.34]$ & 0.097  \\
& Three-mode ADP $-$ nearest-demand & -8.85 & -1.93\% & $[-16.51,-1.19]$ & 0.038  \\
& Low-$\Delta v$ ADP $-$ nearest-demand & -1.45 & -0.32\% & $[-4.60,1.69]$ & 0.185  \\
\bottomrule
\end{tabular}%
}
\end{table}
Table~\ref{tab:policy_return_differences} compares the returns obtained by the
different limited-fuel policies. Each ADP policy was trained three times using
different random seeds. The return of each trained policy was averaged over
50 evaluation rollouts. The statistical comparison therefore uses the averages of the three
 trained policies.

In MEO, the three-mode policy has the higher mean return of the two ADP policies and the shortest mean service delay of the three policies. In both regimes, the mean discounted returns of the three policies are within about 2\% of one another (Table~\ref{tab:policy_return_differences}).

Relative to the low-$\Delta v$ ADP baseline, the three-mode policy reduces the mean service delay by 0.30 days in MEO and 0.11 days in GEO, with availability and normalized downtime nearly unchanged. The faster transfer modes consume propellant earlier, so the operational lifetime is 12.5 days shorter in MEO and 34.9 days shorter in GEO. The three-mode policy thus exchanges propellant for response time.

The returns are close at the nominal degradation rate, where the servicer is utilized for less than half of its operational lifetime. Combining the action counts in Table~\ref{tab:action_count_summary} with the event durations in Table~\ref{tab:model_params_meo_geo_updated}, the servicer under the three-mode policy is in transfer or maintenance for 43.2\% of its operational lifetime in MEO and 44.5\% in GEO. More than half of the demands therefore arrive while the servicer is free, and the choice of the next target is then largely forced, which leaves little room for the policies to differ. The ADP policy selects actions from both their immediate consequences and their estimated effect on future states, accounting jointly for degradation, outstanding demands, servicer location, remaining propellant, and transfer mode, and it can be retrained for different reward weights or operating conditions without designing a new decision rule for each scenario.

To quantify the ADP approximation loss, we constructed a reduced
three-satellite MEO benchmark.  DP and ADP use the same finite state and action
spaces, event durations, reward function, degradation dynamics, and
limited-fuel termination rule.  Exact DP cannot be applied directly to the
full model because degradation age and propellant are continuous, making its
state space non-enumerable; discretizing them finely for nine satellites would
also produce a prohibitively large state space.  For the benchmark, each
satellite is therefore represented by five health--age phases: healthy, new
or late PM demand, and new or late CM demand, where the distinction is
set by the one-day service window.  Continuous-time degradation and
within-event discounted cost accrual are retained during each event. Propellant is
discretized in 100~kg increments, producing 4,125 states.  Both policies were
evaluated on the same 100 stochastic rollouts, each ending at operational fuel
exhaustion.

\begin{table}[H]
\centering
\caption{Exact DP and matched ADP results for the three-satellite benchmark.
The policy gap is
$100(V_{\mathrm{DP}}-V_{\mathrm{ADP}})/|V_{\mathrm{DP}}|$ and is computed
from the exact finite-model policy values.}
\label{tab:exact_dp_adp_gap}
\resizebox{\linewidth}{!}{%
\begin{tabular}{lrrrr}
\toprule
Discounting & Exact DP (\$M) & ADP (\$M) & Absolute gap (\$M) & Relative gap \\
\midrule
Per day (proposed) & 263.082 & 263.045 & 0.037 & 0.0142\% \\
\bottomrule
\end{tabular}%
}
\end{table}

Under the proposed duration-dependent discounting, the exact-DP policy has a
finite-model value of \$263.082M, and the matched ADP policy has a value of
\$263.045M, corresponding to a policy gap of 0.0142\%.  Over the 100 matched
rollouts, their mean discounted returns are \$266.860M and \$266.859M,
respectively; the paired mean difference is only \$0.00020M and its 95\%
confidence interval includes zero.  This agreement validates the ADP on a problem whose optimal policy can be computed exactly.

\subsection{Convergence behavior with increasing constellation size}\label{sec:convergence}

\begin{figure}[h!]
    \centering
        \includegraphics[width=\linewidth]{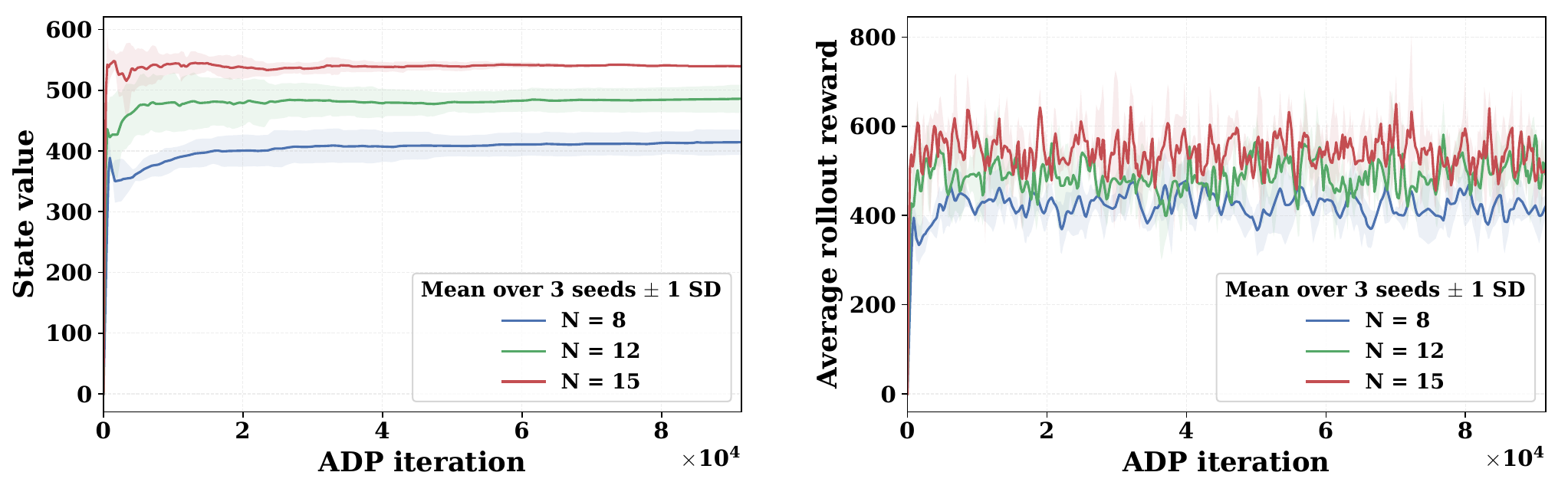}
    \caption{Convergence analysis for increasing constellation sizes: (a) initial post-decision state values and (b) average rollout rewards, both shown as functions of ADP iterations (GEO orbital regime).}
    \label{fig:scalability_convergence}
\end{figure}

To further assess the behavior of the proposed event-based ADP framework, the training procedure is repeated for increasing constellation sizes ranging from 8 to 15 satellites. For each case, the same reward structure, fuel assumptions, and learning parameters are used, while the number of serviceable satellites is varied. The considered orbital regime is GEO. Figure~\ref{fig:scalability_convergence} reports the evolution of the estimated initial post-decision state value and the corresponding average rollout reward during training.

The value curves show that the ADP algorithm remains stable across the different constellation sizes. In all cases, the estimated initial post-decision state value increases during the early iterations and then settles into a relatively stable range. The absolute value of the initial post-decision state increases as the number of satellites increases. This behavior is expected because a larger constellation introduces more potential degradation events and increases the servicing opportunities earlier, helping in gaining more positive reward faster, and the duration of the mission is expected to reduce because of the exhaustion of operational fuel earlier.

Average reward curves provide a quantitative measure of the policy's performance during training. Across the tested constellation sizes, the reward trajectories stabilize, indicating that the learned policies reach consistent operational behavior despite the larger state and action spaces. Overall, these results indicate that the ADP training remains stable across the constellation sizes considered here, ranging from 8 to 15 satellites.

\section{Conclusions and future work}\label{sec:8}
This paper presented an event–based formulation of the multi-satellite maintenance servicing (MSMS) problem under stochastic demand. The MSMS is modeled as a semi-Markov decision process (SMDP), and a hierarchical post-decision ADP solution is developed. The framework integrates condition-based maintenance (CBM), an event-based model that advances by action durations, and an embedded precomputed transfer matrix offering discrete time--fuel trade-off modes. The simulator retains continuous health-state ages and propellant, while aggregation is confined to the value approximation. By avoiding fixed-time discretization, the model naturally handles the asynchronous nature of OOS mission durations (travel and service) over multi-year missions.

The developed model is validated across the MEO and GEO regimes using circular-orbit case studies. In the case studies, the shorter and less propellant-demanding MEO transfers yield a longer operational lifetime and a quicker service response than the GEO transfers, with all other parameters held equal.
With fuel limited, the policy favors early preventive maintenance, reducing the need for later corrective maintenance and limiting downtime. Further, the agent travels more selectively and uses medium- or high-fuel transfers if necessary. The degradation-rate sensitivity analysis further shows that increasing the degradation rate reduces operational lifetime, decreases satellite availability, and increases downtime and failure occurrence, even though the resulting increase in service opportunities can raise economic return.

On a three-satellite benchmark, the value of the ADP policy is within 0.02\% of the exact dynamic programming optimum. In the nine-satellite cases, the three-mode policy shortens the mean service delay relative to a policy restricted to the low-\(\Delta v\) mode by using the faster transfer modes selectively. Satellite degradation, outstanding service needs, servicer location, remaining propellant and action duration enter each decision jointly, and the policy can be retrained when costs or operating conditions change.

There are limitations that suggest clear avenues for extension. The number of satellites considered in this study is up to 15, and the training showed stable performance; however, scalability to substantially larger constellations has not been established and remains an important direction for future investigation. The study assumes a single servicing vehicle with perfect or true state observability. Future work will incorporate (i) multi-servicer coordination and refueling depots, (ii) partial observability  (POMDP variants of the event model) to address the imperfect knowledge of the satellite's health, and (iii) higher-fidelity orbital dynamics, including different orbit types, transfers across multiple orbits, and propulsion options such as low-thrust or mixed-propulsion.

\section*{Acknowledgments}
This work was supported by the \emph{Agence Nationale de la Recherche (ANR)}, France, under the project \textbf{ANR-23-CE10-0006} (Resilient and Sustainable Planning and Management of Future Space Industry Infrastructure with On-Orbit Servicing) for which Prof.~Adam Abdin is the principal investigator.

\bibliographystyle{elsarticle-num-names}
\bibliography{references}

\begin{thebibliography}{30}
\expandafter\ifx\csname natexlab\endcsname\relax\def\natexlab#1{#1}\fi
\providecommand{\url}[1]{\texttt{#1}}
\providecommand{\href}[2]{#2}
\providecommand{\path}[1]{#1}
\providecommand{\DOIprefix}{doi:}
\providecommand{\ArXivprefix}{arXiv:}
\providecommand{\URLprefix}{URL: }
\providecommand{\Pubmedprefix}{pmid:}
\providecommand{\doi}[1]{\href{http://dx.doi.org/#1}{\path{#1}}}
\providecommand{\Pubmed}[1]{\href{pmid:#1}{\path{#1}}}
\providecommand{\bibinfo}[2]{#2}
\ifx\xfnm\relax \def\xfnm[#1]{\unskip,\space#1}\fi
\bibitem[{{ESA Space Debris Office}(2025)}]{esa2025spaceenvironment}
\bibinfo{author}{{ESA Space Debris Office}}, \bibinfo{title}{{ESA's Annual
  Space Environment Report}}, \bibinfo{type}{Technical Report}
  \bibinfo{number}{GEN-DB-LOG-00288-OPS-SD}, European Space Agency (ESA),
  \bibinfo{year}{2025}. \URLprefix
  \url{https://www.sdo.esoc.esa.int/publications/Space_Environment_Report_I9R1_20251021.pdf},
  \bibinfo{note}{accessed: 2026-04-08}.
\bibitem[{Froehlich(2020)}]{froehlich2020orbit}
\bibinfo{author}{A.~Froehlich}, \bibinfo{title}{On-Orbit Servicing: Next
  Generation of Space Activities}, volume~\bibinfo{volume}{26},
  \bibinfo{publisher}{Springer}, \bibinfo{year}{2020}.
  \DOIprefix\doi{10.1007/978-3-030-51559-1}.
\bibitem[{Barnhart and Rughani(2020)}]{BARNHART202083}
\bibinfo{author}{D.~A. Barnhart}, \bibinfo{author}{R.~Rughani},
\newblock \bibinfo{title}{On-orbit servicing ontology applied to recommended
  standards for satellites in earth orbit},
\newblock \bibinfo{journal}{Journal of Space Safety Engineering}
  \bibinfo{volume}{7} (\bibinfo{year}{2020}) \bibinfo{pages}{83--98}.
  \DOIprefix\doi{10.1016/j.jsse.2020.02.002}.
\bibitem[{Shen and Tsiotras(2002)}]{shen2002optimal}
\bibinfo{author}{H.~Shen}, \bibinfo{author}{P.~Tsiotras},
\newblock \bibinfo{title}{Optimal scheduling for servicing multiple satellites
  in a circular constellation},
\newblock in: \bibinfo{booktitle}{AIAA/AAS Astrodynamics Specialist Conference
  and Exhibit}, \bibinfo{year}{2002}, p. \bibinfo{pages}{4907}.
  \DOIprefix\doi{10.2514/6.2002-4907}.
\bibitem[{Bourjolly et~al.(2006)Bourjolly, Gurtuna, and
  Lyngvi}]{bourjolly2006orbit}
\bibinfo{author}{J.-M. Bourjolly}, \bibinfo{author}{O.~Gurtuna},
  \bibinfo{author}{A.~Lyngvi},
\newblock \bibinfo{title}{On-orbit servicing: a time-dependent, moving-target
  traveling salesman problem},
\newblock \bibinfo{journal}{International Transactions in Operational Research}
  \bibinfo{volume}{13} (\bibinfo{year}{2006}) \bibinfo{pages}{461--481}.
  \DOIprefix\doi{10.1111/j.1475-3995.2006.00558.x}.
\bibitem[{G{\"u}rtuna and Tr{\'e}panier(2003)}]{gurtuna2003orbit}
\bibinfo{author}{{\"O}.~G{\"u}rtuna}, \bibinfo{author}{J.~Tr{\'e}panier},
\newblock \bibinfo{title}{On-orbit satellite servicing: a space-based vehicle
  routing problem},
\newblock in: \bibinfo{booktitle}{Operations research in space and air},
  \bibinfo{publisher}{Springer}, \bibinfo{year}{2003}, pp.
  \bibinfo{pages}{123--141}. \DOIprefix\doi{10.1007/978-1-4757-3752-3_8}.
\bibitem[{Zhang et~al.(2019)Zhang, Yang, Wang, Li, Shen, and
  Li}]{zhang2019optimal}
\bibinfo{author}{T.-J. Zhang}, \bibinfo{author}{Y.-K. Yang},
  \bibinfo{author}{B.-H. Wang}, \bibinfo{author}{Z.~Li}, \bibinfo{author}{H.-X.
  Shen}, \bibinfo{author}{H.-N. Li},
\newblock \bibinfo{title}{Optimal scheduling for location geosynchronous
  satellites refueling problem},
\newblock \bibinfo{journal}{Acta Astronautica} \bibinfo{volume}{163}
  (\bibinfo{year}{2019}) \bibinfo{pages}{264--271}.
  \DOIprefix\doi{10.1016/j.actaastro.2019.01.024}.
\bibitem[{Shimane et~al.(2024)Shimane, Gollins, and Ho}]{shimane2024orbital}
\bibinfo{author}{Y.~Shimane}, \bibinfo{author}{N.~Gollins},
  \bibinfo{author}{K.~Ho},
\newblock \bibinfo{title}{Orbital facility location problem for satellite
  constellation servicing depots},
\newblock \bibinfo{journal}{Journal of Spacecraft and Rockets}
  \bibinfo{volume}{61} (\bibinfo{year}{2024}) \bibinfo{pages}{808--825}.
  \DOIprefix\doi{10.48550/arXiv.2302.12191}.
\bibitem[{Ghosh~Dastidar(2010)}]{ghosh2010orbit}
\bibinfo{author}{R.~Ghosh~Dastidar},
\newblock \bibinfo{title}{On orbit satellite servicing from a vehicle routing
  viewpoint},
\newblock in: \bibinfo{booktitle}{AIAA SPACE 2010 Conference \& Exposition},
  \bibinfo{year}{2010}, p. \bibinfo{pages}{8833}.
  \DOIprefix\doi{10.2514/6.2010-8833}.
\bibitem[{Zhang et~al.(2012)Zhang, Luo, and Tang}]{zhang2012hybrid}
\bibinfo{author}{J.~Zhang}, \bibinfo{author}{Y.~Luo},
  \bibinfo{author}{G.~Tang},
\newblock \bibinfo{title}{Hybrid planning for leo long-duration
  multi-spacecraft rendezvous mission},
\newblock \bibinfo{journal}{Science China Technological Sciences}
  \bibinfo{volume}{55} (\bibinfo{year}{2012}) \bibinfo{pages}{233--243}.
  \DOIprefix\doi{10.1007/s11431-011-4662-z}.
\bibitem[{Zhang et~al.(2014)Zhang, Parks, Luo, and
  Tang}]{zhang2014multispacecraft}
\bibinfo{author}{J.~Zhang}, \bibinfo{author}{G.~T. Parks},
  \bibinfo{author}{Y.-z. Luo}, \bibinfo{author}{G.-j. Tang},
\newblock \bibinfo{title}{Multispacecraft refueling optimization considering
  the j 2 perturbation and window constraints},
\newblock \bibinfo{journal}{Journal of Guidance, Control, and Dynamics}
  \bibinfo{volume}{37} (\bibinfo{year}{2014}) \bibinfo{pages}{111--122}.
  \DOIprefix\doi{10.2514/1.61812}.
\bibitem[{Zhou et~al.(2015{\natexlab{a}})Zhou, Yan, Huang, and
  Kong}]{zhou2015mission}
\bibinfo{author}{Y.~Zhou}, \bibinfo{author}{Y.~Yan},
  \bibinfo{author}{X.~Huang}, \bibinfo{author}{L.~Kong},
\newblock \bibinfo{title}{Mission planning optimization for multiple
  geosynchronous satellites refueling},
\newblock \bibinfo{journal}{Advances in Space Research} \bibinfo{volume}{56}
  (\bibinfo{year}{2015}{\natexlab{a}}) \bibinfo{pages}{2612--2625}.
  \DOIprefix\doi{10.1016/j.asr.2015.09.033}.
\bibitem[{Zhou et~al.(2015{\natexlab{b}})Zhou, Yan, Huang, and
  Kong}]{zhou2015optimal}
\bibinfo{author}{Y.~Zhou}, \bibinfo{author}{Y.~Yan},
  \bibinfo{author}{X.~Huang}, \bibinfo{author}{L.~Kong},
\newblock \bibinfo{title}{Optimal scheduling of multiple geosynchronous
  satellites refueling based on a hybrid particle swarm optimizer},
\newblock \bibinfo{journal}{Aerospace Science and Technology}
  \bibinfo{volume}{47} (\bibinfo{year}{2015}{\natexlab{b}})
  \bibinfo{pages}{125--134}. \DOIprefix\doi{10.1016/j.ast.2015.09.024}.
\bibitem[{Zhang et~al.(2016)Zhang, Zhang, and Zhang}]{zhang2016orbit}
\bibinfo{author}{J.~Zhang}, \bibinfo{author}{Y.~Zhang},
  \bibinfo{author}{Q.~Zhang},
\newblock \bibinfo{title}{On-orbit servicing mission planning for
  multi-spacecraft using cdpso},
\newblock in: \bibinfo{booktitle}{International Conference in Swarm
  Intelligence}, \bibinfo{organization}{Springer}, \bibinfo{year}{2016}, pp.
  \bibinfo{pages}{11--18}. \DOIprefix\doi{10.1007/978-3-319-41009-8_2}.
\bibitem[{Zhao et~al.(2016)Zhao, Gurfil, and Zhang}]{zhao2016optimal}
\bibinfo{author}{S.~Zhao}, \bibinfo{author}{P.~Gurfil},
  \bibinfo{author}{J.~Zhang},
\newblock \bibinfo{title}{Optimal servicing of geostationary satellites
  considering earth’s triaxiality and lunisolar effects},
\newblock \bibinfo{journal}{Journal of Guidance, Control, and Dynamics}
  \bibinfo{volume}{39} (\bibinfo{year}{2016}) \bibinfo{pages}{2219--2231}.
  \DOIprefix\doi{10.2514/1.G001424}.
\bibitem[{Han et~al.(2019)Han, Zhang, and Wang}]{han2019orbit}
\bibinfo{author}{C.~Han}, \bibinfo{author}{S.~Zhang},
  \bibinfo{author}{X.~Wang},
\newblock \bibinfo{title}{On-orbit servicing of geosynchronous satellites based
  on low-thrust transfers considering perturbations},
\newblock \bibinfo{journal}{Acta Astronautica} \bibinfo{volume}{159}
  (\bibinfo{year}{2019}) \bibinfo{pages}{658--675}.
  \DOIprefix\doi{10.1016/j.actaastro.2019.01.041}.
\bibitem[{Li and Xu(2020)}]{li2020optimal}
\bibinfo{author}{C.~Li}, \bibinfo{author}{B.~Xu},
\newblock \bibinfo{title}{Optimal scheduling of multiple sun-synchronous orbit
  satellites refueling},
\newblock \bibinfo{journal}{Advances in Space Research} \bibinfo{volume}{66}
  (\bibinfo{year}{2020}) \bibinfo{pages}{345--358}.
  \DOIprefix\doi{10.1016/j.asr.2020.03.049}.
\bibitem[{Sarton~du Jonchay et~al.(2021)Sarton~du Jonchay, Chen, Gunasekara,
  and Ho}]{sarton2021framework}
\bibinfo{author}{T.~Sarton~du Jonchay}, \bibinfo{author}{H.~Chen},
  \bibinfo{author}{O.~Gunasekara}, \bibinfo{author}{K.~Ho},
\newblock \bibinfo{title}{Framework for modeling and optimization of on-orbit
  servicing operations under demand uncertainties},
\newblock \bibinfo{journal}{Journal of Spacecraft and Rockets}
  \bibinfo{volume}{58} (\bibinfo{year}{2021}) \bibinfo{pages}{1157--1173}.
  \DOIprefix\doi{10.2514/1.A34978}.
\bibitem[{Sarton~du Jonchay et~al.(2022)Sarton~du Jonchay, Chen, Isaji,
  Shimane, and Ho}]{sarton2022orbit}
\bibinfo{author}{T.~Sarton~du Jonchay}, \bibinfo{author}{H.~Chen},
  \bibinfo{author}{M.~Isaji}, \bibinfo{author}{Y.~Shimane},
  \bibinfo{author}{K.~Ho},
\newblock \bibinfo{title}{On-orbit servicing optimization framework with
  high-and low-thrust propulsion tradeoff},
\newblock \bibinfo{journal}{Journal of Spacecraft and Rockets}
  \bibinfo{volume}{59} (\bibinfo{year}{2022}) \bibinfo{pages}{33--48}.
  \DOIprefix\doi{10.2514/1.A35094}.
\bibitem[{Sorenson and Pinkley(2023)}]{sorenson2023multi}
\bibinfo{author}{S.~E. Sorenson}, \bibinfo{author}{S.~G.~N. Pinkley},
\newblock \bibinfo{title}{Multi-orbit routing and scheduling of refuellable
  on-orbit servicing space robots},
\newblock \bibinfo{journal}{Computers \& Industrial Engineering}
  \bibinfo{volume}{176} (\bibinfo{year}{2023}) \bibinfo{pages}{108852}.
  \DOIprefix\doi{10.1016/j.cie.2022.108852}.
\bibitem[{Claret and Abdin(2025)}]{claret2025}
\bibinfo{author}{N.~Claret}, \bibinfo{author}{A.~Abdin},
\newblock \bibinfo{title}{Enhancing {Space} {Resilience}: {An} {Integrated}
  {Maintenance} and {Routing} {Optimization} {Framework} for {On}-{Orbit}
  {Servicing} {Missions}},
\newblock in: \bibinfo{booktitle}{18th {International} {Conference} on {Space}
  {Operations} ({SpaceOps} 2025)}, \bibinfo{address}{Montreal (Canada),
  Canada}, \bibinfo{year}{2025}. \URLprefix
  \url{https://hal.science/hal-05094217}.
\bibitem[{L{\'o}pez~Rivera et~al.(2024)L{\'o}pez~Rivera, Marcovaldi,
  Ram{\'\i}rez, Cuenca, and Bermejo}]{lopez2024design}
\bibinfo{author}{A.~L{\'o}pez~Rivera}, \bibinfo{author}{L.~Marcovaldi},
  \bibinfo{author}{J.~Ram{\'\i}rez}, \bibinfo{author}{A.~Cuenca},
  \bibinfo{author}{D.~Bermejo},
\newblock \bibinfo{title}{Design and optimization of multi-rendezvous
  manoeuvres based on reinforcement learning and convex optimization},
\newblock \bibinfo{journal}{arXiv e-prints}  (\bibinfo{year}{2024})
  \bibinfo{pages}{arXiv--2411}. \DOIprefix\doi{10.48550/arXiv.2411.11778}.
\bibitem[{Verstraete et~al.(2018)Verstraete, Anderson, St.~Louis, and
  Hudson}]{verstraete2018geosynchronous}
\bibinfo{author}{A.~W. Verstraete}, \bibinfo{author}{D.~Anderson},
  \bibinfo{author}{N.~M. St.~Louis}, \bibinfo{author}{J.~Hudson},
\newblock \bibinfo{title}{Geosynchronous earth orbit robotic servicer mission
  design},
\newblock \bibinfo{journal}{Journal of Spacecraft and Rockets}
  \bibinfo{volume}{55} (\bibinfo{year}{2018}) \bibinfo{pages}{1444--1452}.
  \DOIprefix\doi{10.2514/1.A33945}.
\bibitem[{Abdin(2025)}]{abdin2025}
\bibinfo{author}{A.~Abdin},
\newblock \bibinfo{title}{Strategic {Management} of {On}-{Orbit} {Servicing}:
  {Leveraging} {Operations} {Research} {Methods} for {Enhanced} {Mission}
  {Planning} and {Scheduling}},
\newblock in: \bibinfo{booktitle}{18th {International} {Conference} on {Space}
  {Operations} ({SpaceOps} 2025)}, \bibinfo{address}{Montreal (Canada),
  Canada}, \bibinfo{year}{2025}. \URLprefix
  \url{https://hal.science/hal-05094300}.
\bibitem[{Chen et~al.(2018)Chen, Lapin, Ukai, Lei, and
  Ho}]{chen2018optimization}
\bibinfo{author}{H.~Chen}, \bibinfo{author}{A.~Lapin},
  \bibinfo{author}{T.~Ukai}, \bibinfo{author}{C.~Lei}, \bibinfo{author}{K.~Ho},
\newblock \bibinfo{title}{Optimization for large-scale multi-mission space
  campaign design by approximate dynamic programming},
\newblock in: \bibinfo{booktitle}{2018 AIAA SPACE and Astronautics Forum and
  Exposition}, \bibinfo{year}{2018}, p. \bibinfo{pages}{5287}.
  \DOIprefix\doi{10.2514/6.2018-5287}.
\bibitem[{Alvarez et~al.(2020)Alvarez, Lopez-Campos, Stegmaier, Mancilla-David,
  Schurch, and Angulo}]{alvarezConditionBasedMaintenanceModel2020}
\bibinfo{author}{C.~Alvarez}, \bibinfo{author}{M.~Lopez-Campos},
  \bibinfo{author}{R.~Stegmaier}, \bibinfo{author}{F.~Mancilla-David},
  \bibinfo{author}{R.~Schurch}, \bibinfo{author}{A.~Angulo},
\newblock \bibinfo{title}{A {Condition}-{Based} {Maintenance} {Model}
  {Including} {Resource} {Constraints} on the {Number} of {Inspections}},
\newblock \bibinfo{journal}{IEEE Transactions on Reliability}
  \bibinfo{volume}{69} (\bibinfo{year}{2020}) \bibinfo{pages}{1165--1176}.
  \URLprefix \url{https://ieeexplore.ieee.org/document/8932553/}.
  \DOIprefix\doi{10.1109/TR.2019.2955558}.
\bibitem[{Powell(2011)}]{powell2007approximate}
\bibinfo{author}{W.~B. Powell}, \bibinfo{title}{Approximate Dynamic
  Programming: Solving the Curses of Dimensionality}, \bibinfo{edition}{2nd}
  ed., \bibinfo{publisher}{John Wiley \& Sons}, \bibinfo{address}{Hoboken, NJ},
  \bibinfo{year}{2011}. \DOIprefix\doi{10.1002/9781118029176}.
\bibitem[{George et~al.(2008)George, Powell, and Kulkarni}]{george2008value}
\bibinfo{author}{A.~George}, \bibinfo{author}{W.~B. Powell},
  \bibinfo{author}{S.~R. Kulkarni},
\newblock \bibinfo{title}{Value function approximation using multiple
  aggregation for multiattribute resource management},
\newblock \bibinfo{journal}{Journal of Machine Learning Research}
  \bibinfo{volume}{9} (\bibinfo{year}{2008}) \bibinfo{pages}{2079--2111}.
  \URLprefix \url{https://jmlr.org/papers/v9/george08a.html}.
\bibitem[{Kelso(2026)}]{celestrak}
\bibinfo{author}{T.~S. Kelso}, \bibinfo{title}{Celestrak: Current gp element
  sets}, \bibinfo{howpublished}{\url{https://celestrak.org/}},
  \bibinfo{year}{2026}. \bibinfo{note}{Accessed: 2026-04-21}.
\bibitem[{Mozo-Garc{\'\i}a et~al.(2001)Mozo-Garc{\'\i}a, Herr{\'a}iz-Monseco,
  Mart{\'\i}n-Peir{\'o}, and Romay-Merino}]{mozo2001galileo}
\bibinfo{author}{{\'A}.~Mozo-Garc{\'\i}a},
  \bibinfo{author}{E.~Herr{\'a}iz-Monseco}, \bibinfo{author}{A.~B.
  Mart{\'\i}n-Peir{\'o}}, \bibinfo{author}{M.~M. Romay-Merino},
\newblock \bibinfo{title}{Galileo constellation design},
\newblock \bibinfo{journal}{GPS Solutions} \bibinfo{volume}{4}
  (\bibinfo{year}{2001}) \bibinfo{pages}{9--15}.
  \DOIprefix\doi{10.1007/PL00012870}.

\end{thebibliography}
\newpage
\section{Appendix}\label{appendix}
\subsection{Post-decision aggregation hierarchy}
\label{app:aggregation_hierarchy}

\begin{figure}[htbp]
\centering
\includegraphics[width=\textwidth]{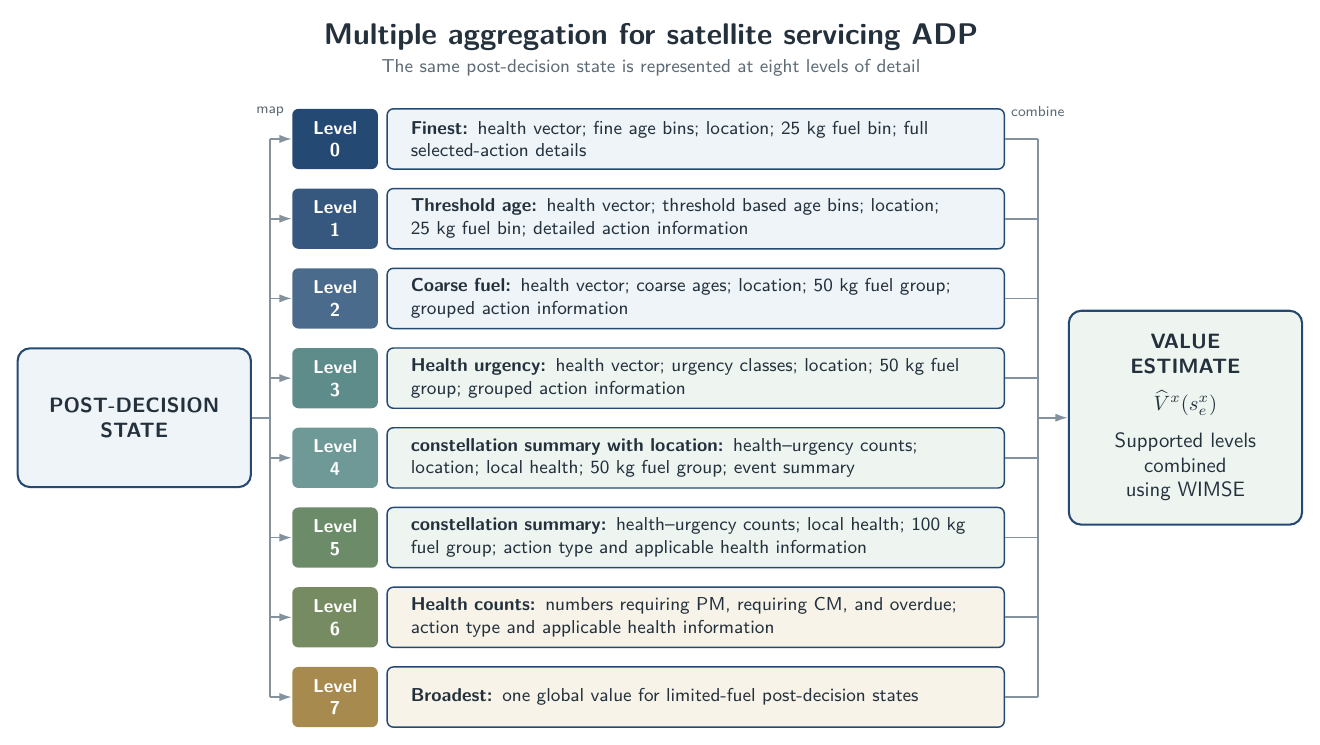}
\caption{Eight-level post-decision value-function aggregation hierarchy for
the limited-fuel satellite-servicing problem.}
\label{fig:aggregation_hierarchy}
\end{figure}

Aggregation is used only to store and retrieve the post-decision value approximation; the simulator state itself is not aggregated. Each post-decision state is mapped to the eight levels shown in Fig.~\ref{fig:aggregation_hierarchy}, ranging from the finest representation
at Level~0 to one global value cell at Level~7. Levels with sufficient
observations are used to estimate the post-decision value through the WIMSE
procedure described in Section~\ref{sec:pd_value_app}.

\subsection{ MEO infinite fuel training curves}
\newpage
\subsection{GEO infinite fuel training curves}
\newpage
\subsection{Multi-satellite convergence curves}
\subsection{MEO orbital parameters considered}
\begin{table}[h!]
\centering
\caption{Orbital parameters of the selected MEO constellation.}
\label{tab:meo_orbital_parameters}
\begin{tabular}{c c c c c c c}
\hline
\textbf{\#} & \textbf{Satellite} & \textbf{$a$ (km)} & \textbf{$e$} &
\textbf{$i$ (\textdegree)} & \textbf{$\Omega$ (\textdegree)} &
\textbf{$\nu$ (\textdegree)} \\
\hline
1 & Sat 1 & 29600.2 & 0.0 & 57.201 & 353.102 & 90.289 \\
2 & Sat 2 & 29600.2 & 0.0 & 57.201 & 353.102 & 144.818 \\
3 & Sat 3 & 29600.2 & 0.0 & 57.201 & 353.102 & 262.417 \\
4 & Sat 4 & 29600.2 & 0.0 & 57.201 & 353.102 & 14.182 \\
5 & Sat 5 & 29600.2 & 0.0 & 57.201 & 353.102 & 264.946 \\
6 & Sat 6 & 29600.2 & 0.0 & 57.201 & 353.102 & 98.388 \\
7 & Sat 7 & 29600.2 & 0.0 & 57.201 & 353.102 & 336.440 \\
8 & Sat 8 & 29600.2 & 0.0 & 57.201 & 353.102 & 309.375 \\
9 & Sat 9 & 29600.2 & 0.0 & 57.201 & 353.102 & 74.725 \\
\hline
\end{tabular}
\end{table}

\subsection{GEO orbital parameters considered}
\begin{table}[h!]
\centering
\caption{Orbital parameters of the selected GEO satellites.}
\label{tab:selected_geo_orbital_parameters}
\begin{tabular}{c c c c c c}
\hline
\textbf{\#} & \textbf{Satellite} & \textbf{$r$ (km)} & \textbf{$e$} &
\textbf{$i$ (\textdegree)} & \textbf{$\nu$ (\textdegree)} \\
\hline
1 & Sat 1 & 42163.83 & 0.0 & 0.0 & 305.99 \\
2 & Sat 2  & 42154.95 & 0.0 & 0.0 &  21.76 \\
3 & Sat 3 & 42159.84 & 0.0 & 0.0 &  12.73 \\
4 & Sat 4  & 42174.44 & 0.0 & 0.0 & 180.09 \\
5 & Sat 5  & 42172.44 & 0.0 & 0.0 & 207.75 \\
6 & Sat 6  & 42153.63 & 0.0 & 0.0 & 352.90 \\
7 & Sat 7 & 42165.12 & 0.0 & 0.0 & 272.89 \\
8 & Sat 8 & 42162.81 & 0.0 & 0.0 & 293.95 \\
9 & Sat 9  & 42157.34 & 0.0 & 0.0 & 318.84 \\
\hline
\end{tabular}
\end{table}

\end{document}